\documentclass{article}

\usepackage{microtype}
\usepackage{graphicx}
\usepackage{booktabs} 

\usepackage{hyperref}

\usepackage[preprint]{icml2027}

\usepackage{amsmath}
\usepackage{amssymb}

\usepackage[capitalize,noabbrev]{cleveref}

\usepackage{tikz}
\usetikzlibrary{arrows.meta,calc,positioning}

\definecolor{ink}{HTML}{203B38}
\definecolor{arrowgray}{HTML}{667773}
\definecolor{muted}{HTML}{61726C}
\definecolor{mintdark}{RGB}{14,138,96}
\definecolor{yellowpale}{RGB}{248,244,208}
\definecolor{bluepale}{RGB}{232,241,255}
\definecolor{deepmintpale}{RGB}{218,239,230}
\definecolor{mintpale}{RGB}{236,250,244}
\definecolor{fig-purple}{RGB}{132,94,190}
\definecolor{fig-green}{RGB}{67,136,98}
\definecolor{exink}{HTML}{203B38}
\definecolor{exarrow}{HTML}{667773}
\definecolor{amber}{HTML}{C1934A}
\colorlet{green}{mintdark}
\colorlet{olive}{mintdark}
\colorlet{blue}{mintdark!65!black}

\tikzset{
  flow/.style={-{Latex[length=2.1mm]},draw=arrowgray,line width=.8pt},
  title/.style={font=\sffamily\bfseries\fontsize{8.925}{10.625}\selectfont,text=ink,align=center},
  label/.style={font=\sffamily\fontsize{7.65}{8.925}\selectfont,text=muted,align=center},
  badge/.style={rounded corners=3pt,fill=white,draw=ink!15,inner xsep=7pt,inner ysep=3pt,
                font=\sffamily\fontsize{8.075}{9.35}\selectfont,text=ink}}

\newcommand{\doc}[3]{\begin{scope}[shift={(#1,#2)},scale=.85]
  \draw[draw=#3!65,fill=white,rounded corners=1pt] (-.22,-.30) rectangle (.22,.30);
  \fill[#3!65] (-.14,.12) rectangle (.14,.19);
  \foreach \y in {-.01,-.10,-.19}{\draw[#3!40,line width=.6pt](-.14,\y)--(.14,\y);}
  \end{scope}}

\newcommand{\figname}{Fig.}
\newcommand{\figsname}{Figures}
\newcommand{\figref}[1]{\figname~\ref{#1}}
\newcommand{\figsref}[2]{\figsname~\ref{#1} and~\ref{#2}}

\newcommand{\myparag}[1]{\smallskip\noindent\textbf{#1}\;}

\newif\ifshownotes
\shownotesfalse
\ifshownotes
  \newcommand\EX[1]{\textcolor{orange}{[\textbf{Experiments TODO:} #1]}}
  \newcommand\HPc[1]{\textcolor{blue}{[\textbf{Hippolyte:} #1]}}

\else
  \newcommand\EX[1]{}
  \newcommand\HPc[1]{}
\fi

\usepackage{xcolor}
\usepackage[most]{tcolorbox}

\newtcolorbox{takeaway}[1][]{
    enhanced,
    breakable,
    frame hidden,                         
    boxrule=0pt,                          
    borderline west={3pt}{0pt}{black!75}, 
    colback=teal!8,                      
    sharp corners,                        
    top=4pt, bottom=4pt,                  
    left=8pt, right=8pt,                  
    fonttitle=\bfseries,                  
    coltitle=black!95,                    
    title={Takeaway.},                 
    attach title to upper,                
    after title={\enskip}, 
    #1                                    
}

\newcommand{\omitnote}[1]{{\normalfont\scriptsize\itshape\color{black!55}[#1]}}

\newtcblisting{promptbox}[2][]{
    enhanced,
    breakable,
    listing only,
    colback=black!2,
    colframe=black!25,
    colbacktitle=black!8,
    coltitle=black!90,
    boxrule=0.5pt,
    arc=2pt,
    top=5pt, bottom=5pt,
    left=7pt, right=7pt,
    toptitle=3pt, bottomtitle=3pt,
    fonttitle=\bfseries\footnotesize\sffamily,
    title={#2},
    listing options={
        basicstyle=\ttfamily\scriptsize,
        breaklines=true,
        breakatwhitespace=true,
        breakindent=0pt,
        columns=fullflexible,
        keepspaces=true,
        escapeinside={(*@}{@*)}
    },
    #1
}

\icmltitlerunning{How Data Exposure Shapes Fact Acquisition and Forgetting in LLMs}
\begin{document}

\twocolumn[
\icmltitle{Continual Learning from a Year of News: How Data Exposure Shapes\\Fact Acquisition and Forgetting in LLMs}



\icmlsetsymbol{equal}{*}

\begin{icmlauthorlist}
\icmlauthor{Hippolyte Pilchen}{equal,yyy,zzz}
\icmlauthor{Franck Signe Talla}{equal,yyy,xxx}
\icmlauthor{Romain Fabre}{yyy}
\icmlauthor{Maxime Peyrard}{zzz}
\icmlauthor{Eric Gaussier}{zzz}
\icmlauthor{François Yvon}{xxx}
\icmlauthor{Patrick Pérez}{uuu}
\icmlauthor{Edouard Grave}{uuu}
\end{icmlauthorlist}

\icmlaffiliation{yyy}{Kyutai, Paris}
\icmlaffiliation{xxx}{Sorbonne Université, CNRS, Institute of Intelligent Systems and Robotics, Paris}
\icmlaffiliation{zzz}{Univ. Grenoble Alpes, CNRS, Grenoble INP, LIG, Grenoble}
\icmlaffiliation{uuu}{Kyutai, now at Google DeepMind}

\icmlcorrespondingauthor{Hippolyte Pilchen}{hippolyte.pilchen@kyutai.org}
\icmlcorrespondingauthor{Franck Signe Talla}{franck.signe-talla@kyutai.org}

\icmlkeywords{Machine Learning, ICML}

\vskip 0.3in
]



\printAffiliationsAndNotice{\icmlEqualContribution} 

%

\newcommand{\fix}{\marginpar{FIX}}
\newcommand{\new}{\marginpar{NEW}}

\begin{abstract}
While continual pre-training (CPT) is a cost-effective alternative to retraining large language models, how models acquire and retain factual knowledge from naturally occurring data remains poorly understood. We introduce a realistic testbed that sequentially trains models on unseen 2025 Common Crawl News data and evaluates them on 206k generated questions. Our analysis shows that fact acquisition depends mainly on how often a fact is stated and on the diversity of the documents stating it. Frequent statements alone do not guarantee long-term retention; instead, retention depends on the subsequent data distribution. Later mentions of the answer strongly predict retention, especially in related contexts. Interventions on later training data confirm that exposure to the answer entity and its context both drive retention. We confirm that these learning and forgetting dynamics generalize across model families and sizes. We open-source our testbed (pipeline code and QA\footnote{\href{https://huggingface.co/datasets/kyutai/CLKairosNewsQA}{CLKairosNewsQA}}) to help the community design better CPT strategies.
\end{abstract}

\begin{figure}[!ht]
    \centering
    \includegraphics[width=0.73\linewidth]{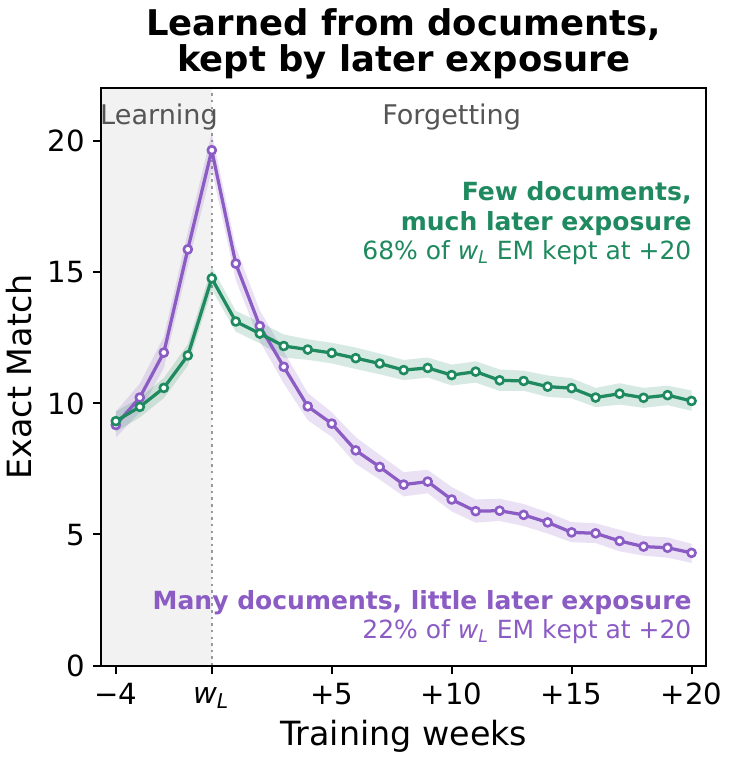}
    \caption{Exact Match (EM) of two groups of facts around their $w_L$, the last week with stating documents. Facts stated by many documents but whose answer entity is rarely mentioned afterwards are learned better at $w_L$ (\textbf{\textcolor{fig-purple}{purple}}). Facts whose answer entity keeps appearing in later news (\textbf{\textcolor{fig-green}{green}}) retain far more: 20 weeks later they are still correct 10.1\% of the time against 4.3\%.}
    \label{fig:teaser}
    \vspace{-1em}
\end{figure}

\section{Introduction}
Keeping large language models (LLMs) up to date usually requires retraining them from scratch on fresh datasets \citep{yang2025qwen3technicalreport,olmo2025olmo3,mistralai2026mistrallarge4}. Because this exhaustive process is costly and time-consuming, continual learning has emerged as a compelling alternative that seeks to integrate new knowledge directly into an already pre-trained model. However, this approach faces a major obstacle: distribution shifts in new data often trigger catastrophic forgetting. This can degrade knowledge acquired during pre-training \citep{luo2025empiricalstudycatastrophicforgetting}.

Researchers have proposed various mitigation strategies. These include replaying historical data \citep{abbes2025revisitingreplaygradientalignment} or applying specialized optimization methods \citep{li2025ticlm}. These techniques remain impractical for modern open-source models due to performance trade-offs \citep{ibrahim2024simplescalablestrategiescontinually,li2025ticlm}. Overcoming these limitations requires understanding the underlying learning and forgetting dynamics of continual pre-training. While these dynamics have inspired extensive analytical studies \citep{AllenZhu-icml2024-tutorial,gu2025datamixinginducephase}, most rely on synthetic data. Synthetic environments allow strict control over facts and entities. Unfortunately, they induce artificial learning behaviors that can fail to reflect real-world applications \citep{liu2024bestpracticeslessonslearned}.

We address this gap by proposing a controlled, yet realistic continual pre-training setup. We sequentially train base models on chronologically ordered Common Crawl News\footnote{\href{https://data.commoncrawl.org/crawl-data/CC-NEWS/index.html}{CC-NEWS}} data. This dataset features labeled facts and events. To study the impact of data exposure, we design a custom question-answering evaluation dataset. It targets factual information extracted, on a weekly basis, from the news corpus, thus providing a robust testbed to monitor how models acquire and lose information. We evaluate downstream performance on checkpoints saved regularly. We use this setup to analyze training dynamics and report the following contributions:
\begin{itemize}
\item We introduce a continual pre-training testbed using sequential news data consisting of 13.2B tokens of labeled articles. It enables precise measurements of how data exposure impacts learning and forgetting.
\item We investigate the training dynamics underlying knowledge acquisition. We show that the amount and diversity of supporting documents improve fact acquisition, but barely affect long-term retention (\figref{fig:teaser}).
\item We reveal that retention of learned facts heavily depends on how subsequent training data relates back to them, their context, and their associated entities.
\item We confirm that our observations regarding learning and forgetting dynamics hold true across various open-weight model families and parameter counts.
\end{itemize}

\section{A Real-World Testbed for Factual Learning}
\label{sec:testbed}

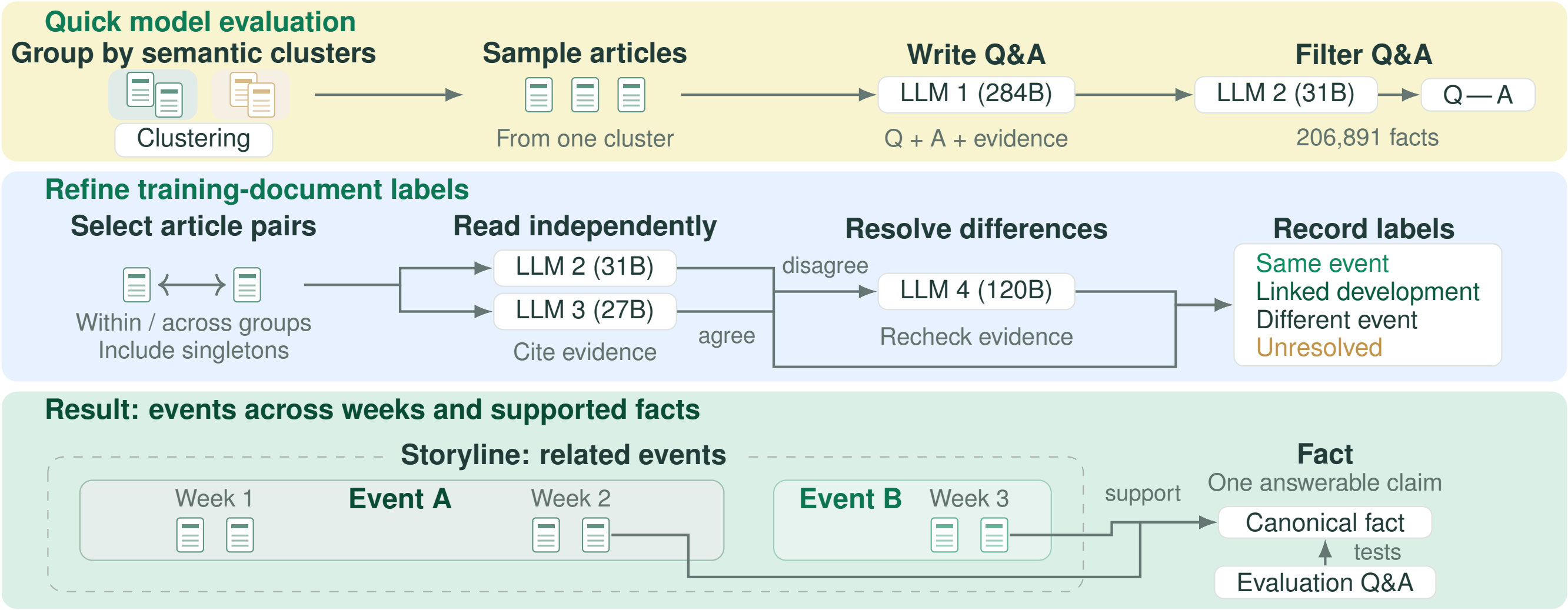
\begin{figure*}[!t]
\centering
\begin{tikzpicture}[
    x=.8cm,
    y=.75cm,
    title/.append style={inner ysep=1pt},
    label/.append style={inner ysep=1pt},
    badge/.append style={inner ysep=2pt}
]

\path[use as bounding box] (-.1,.05) rectangle (22.1,-9.16);


\fill[yellowpale,rounded corners=5pt]
    (0,0) rectangle (22,-2.4);

\node[title,anchor=west,text=olive!90!black]
    at (.45,-.3){Quick model evaluation};

\foreach \x/\t in {
    2.7/Group by semantic clusters,
    8.2/Sample articles,
    13.7/Write Q\&A,
    19.2/Filter Q\&A
}{
    \node[title] at (\x,-.8){\t};
}

\fill[blue!12,rounded corners=4pt]
    (1.5,-1.78) rectangle (2.75,-1.02);
\fill[amber!15,rounded corners=4pt]
    (2.95,-1.78) rectangle (4.05,-1.02);

\doc{1.95}{-1.32}{blue}
\doc{2.35}{-1.48}{blue}
\doc{3.4}{-1.32}{amber}
\doc{3.65}{-1.48}{amber}

\node[badge,inner ysep=1.5pt]
    at (2.7,-2.08){Clustering};

\doc{7.55}{-1.4}{blue}
\doc{8.2}{-1.4}{blue}
\doc{8.85}{-1.4}{blue}

\node[label] at (8.2,-2.05){From one cluster};

\node[badge] (writer)
    at (13.7,-1.4){LLM 1 (284B)};

\node[label] at (13.7,-2.05){Q + A + evidence};

\node[badge] (filter)
    at (18.05,-1.4){LLM 2 (31B)};

\node[badge] (qaout)
    at (20.75,-1.4){Q\,|\,A};

\draw[flow] (filter.east)--(qaout.west);

\node[label] at (19.2,-2.05){206,891 facts};

\draw[flow] (4.4,-1.4)--(6.5,-1.4);
\draw[flow] (9.55,-1.4)--(writer.west);
\draw[flow] (writer.east)--(filter.west);


\fill[bluepale,rounded corners=5pt]
    (0,-2.55) rectangle (22,-5.7);

\node[title,anchor=west,text=green!85!black]
    at (.45,-2.85){Refine training-document labels};

\foreach \x/\t in {
    2.7/Select article pairs,
    8.2/Read independently,
    13.7/Resolve differences,
    19.2/Record labels
}{
    \node[title] at (\x,-3.4){\t};
}

\doc{1.9}{-4.25}{blue}
\doc{3.45}{-4.25}{blue}

\draw[flow,<->] (2.2,-4.25)--(3.15,-4.25);

\node[label,align=center] at (2.7,-5.05){
    Within / across groups\\
    Include singletons
};

\node[badge,inner ysep=2pt] (g)
    at (8.2,-4){LLM 2 (31B)};

\node[badge,inner ysep=2pt] (q)
    at (8.2,-4.65){LLM 3 (27B)};

\draw[flow]
    (4.25,-4.25)
    --(5.6,-4.25)
    --(5.6,-4)
    --(g.west);

\draw[flow]
    (5.6,-4.25)
    --(5.6,-4.65)
    --(q.west);

\node[label] at (8.2,-5.25){Cite evidence};

\node[badge,inner ysep=2pt] (judge)
    at (13.7,-4.35){LLM 4 (120B)};

\draw[draw=arrowgray,line width=.8pt]
    (g.east)
    --(10.85,-4)
    --(10.85,-4.65)
    --(q.east);

\draw[flow]
    (10.85,-4.35)
    --node[
        label,
        above=3pt,
        font=\sffamily\fontsize{7.225}{8.5}\selectfont
    ]{disagree}
    (judge.west);

\node[label] at (13.7,-5.02){Recheck evidence};

\node[
    badge,
    align=left,
    inner ysep=3pt,
    font=\sffamily\fontsize{8.075}{9}\selectfont
] (out) at (19.2,-4.55){
    \textcolor{green}{Same event}\\
    \textcolor{blue}{Linked development}\\
    Different event\\
    \textcolor{amber}{Unresolved}
};

\draw[flow]
    (judge.east)
    --(16.5,-4.35)
    --(16.5,-4.55)
    --(out.west);

\draw[flow]
    (10.85,-4.65)
    --node[
        label,
        left=2pt,
        font=\sffamily\fontsize{7.225}{8.5}\selectfont
    ]{agree}
    (10.85,-5.48)
    --(16.5,-5.48)
    --(16.5,-4.55)
    --(out.west);


\fill[deepmintpale,rounded corners=5pt]
    (0,-5.85) rectangle (22,-9.11);

\node[title,anchor=west,text=blue!85!black]
    at (.45,-6.15)
    {Result: events across weeks and supported facts};

\draw[draw=muted!55,dashed,rounded corners=5pt]
    (.65,-6.83) rectangle (15.2,-8.85);

\node[title,fill=deepmintpale,inner xsep=4pt]
    at (7.9,-6.83){Storyline: related events};

\filldraw[
    fill=blue!10,
    draw=blue!40,
    rounded corners=4pt
] (1.1,-7.18) rectangle (10.15,-8.38);

\filldraw[
    fill=green!10,
    draw=green!40,
    rounded corners=4pt
] (10.85,-7.18) rectangle (14.75,-8.38);

\node[title,text=blue!85!black]
    at (5.6,-7.45){Event A};

\node[title,text=green!85!black,anchor=west]
    at (11.05,-7.45){Event B};

\foreach \x/\w in {3/1,8/2,13.6/3}{
    \node[label] at (\x,-7.45){Week \w};
}

\doc{2.65}{-8}{blue}
\doc{3.35}{-8}{blue}
\doc{7.65}{-8}{blue}
\doc{8.35}{-8}{blue}
\doc{13.25}{-8}{green}
\doc{13.95}{-8}{green}

\node[title] at (18.6,-6.78){Fact};

\node[label] at (18.6,-7.21){One answerable claim};

\node[
    badge,
    inner ysep=2pt,
    minimum width=2.4cm
] (fact) at (18.6,-7.81){Canonical fact};

\draw[flow]
    (8.57,-8)
    --(9.65,-8)
    --(9.65,-8.63)
    --(16,-8.63)
    --(16,-7.81)
    --(fact.west);

\draw[flow]
    (14.17,-8)
    --(15.6,-8)
    --(15.6,-7.81)
    --(fact.west);

\node[
    label,
    anchor=west,
    font=\sffamily\fontsize{7.225}{8.5}\selectfont
] at (15.35,-7.41){support};

\node[
    badge,
    inner ysep=2pt,
    minimum width=2.4cm
] (qa) at (18.6,-8.71){Evaluation Q\&A};

\draw[flow] (qa.north)--(fact.south);

\node[
    label,
    anchor=west,
    font=\sffamily\fontsize{7.225}{8.5}\selectfont
] at (18.85,-8.26){tests};

\end{tikzpicture}
\caption{\textbf{From rapid question generation to precise document labels.} We cluster articles by topic with ModernBERT and sample each cluster to generate evidence-grounded QA pairs for fast evaluation. Next, we refine training-document labels via independent pairwise reviews, breaking ties with a third model. This hierarchy links multi-week event groups, storyline events, and cross-article facts. Models used: DeepSeek V4 Flash 284B (1), Gemma 4 31B (2), Qwen 3.8 27B (3), and GPT-OSS 120B (4); see examples in App.~\ref{sec:appendix-testbed} and \figref{fig:examples-testbed}.}
\label{fig:testbed-hierarchy}
\vspace{-1em}
\end{figure*}

\subsection{Motivations}

Most recent analyses of learning dynamics rely on synthetic data, especially synthetic biography datasets, following the setting introduced by \citet{AllenZhu-icml2024-tutorial}. While providing tight control over every aspect of the training distribution, which is useful to derive mechanistic analyses, this setup yields conclusions that are difficult to extrapolate to real data. 
We thus focus on creating a new testbed based on Common Crawl News (CC-News), a corpus of news articles crawled from the internet across years. By using real-world data, we aim to account for complex entity interactions across time and overlaps between different pieces of knowledge \citep{liška2022streamingqabenchmarkadaptationnew}, an intrinsic feature of most web text. The dated news articles let us select subsets published after models' documented training cutoffs. We create a realistic setting to study how a model learns and forgets new knowledge, taking into account the interactions between the new data, the pre-training and the model's internal representations.

\subsection{Dataset curation and labeling}

We build our continual training corpus from the 2025 snapshot of CC-News using the open-source Dactory pipeline,\footnote{\href{https://github.com/kyutai-labs/dactory}{Dactory}} retaining English documents (identified via fastText\footnote{\href{https://fasttext.cc}{fastText}}) between 500 and one million characters while excluding financial news, which is dominated by daily market figures rather than lasting knowledge. We intentionally skip deduplication because news is naturally redundant, and repeated coverage is precisely the exposure we study. This yields a $13.2$B-token corpus of 14.5~million articles spanning 52~weeks. 

Within this corpus, we define an \emph{entity} as a uniquely identifiable referent (such as a person, organization, or place) represented by a canonical name and its aliases, a \emph{fact} as an atomic, time-anchored statement stated in at least one training document (e.g., \textit{``Aster acquires Brio in 2025''} under the two events: \textit{the acquisition} and \textit{a later job cuts}), and an \emph{event} as a unique happening at a specific point in time \citep{allan1998topic,min2023factscore}, see examples in~\figref{fig:examples-testbed}. Because follow-up reporting often restates earlier facts, multiple events can state the same fact. All fact and event labels are extracted using prompted LLMs (App.~\ref{sec:gen_pipe_prompts}) and the following pipeline.

We first build our QA dataset from clustered news articles to capture consistent cross-source reports rather than single-source artifacts. We cluster articles weekly using ModernBERT embeddings \citep{nussbaum2024nomic}, retaining clusters with at least 10 articles from at least three sources. To include rare facts and vary exposure, we keep all large clusters ($\ge 40$ articles) plus a fixed weekly sample of smaller ones (10--39 articles), selecting 63k clusters (10\% of clusters, 30\% of the corpus). For each cluster, DeepSeek V4 Flash \citep{deepseekai2026deepseekv4} (LLM~1) reads up to 30~articles across days and sources to extract \emph{facts} and closed book question whose answers are single name entities unguessable from pre-2025 texts, alongside a date reference, verbatim evidence sentences in the associated news articles, and answer \emph{aliases} (e.g., surnames, acronyms). We selected LLM~1 and refined its prompts via iterative manual inspection, verifying verbatim evidence matches, as weaker models frequently conflated distinct subjects within clusters.

We then turn these questions into a clean evaluation testbed via three filters (\figref{fig:testbed-hierarchy}): (1) \emph{one question per fact}, using Gemma 4 31B \citep{gemmateam2026gemma4technicalreport} (LLM~2) to group cross-week duplicates, keep the clearest wording, and merge answers into one canonical name and alias set; (2) \emph{new knowledge only}, discarding questions answered correctly by any base checkpoint; and (3) \emph{unambiguous questions}, using LLM~2 and rule-based checks to retain only occurrences from 2025 with a single named answer, an explicit year, and no answer leakage.

Finally, to flag every occurrence of each fact across the 14.5M-document corpus, we label training articles along two dimensions (\figref{fig:testbed-hierarchy}): whether an article states a fact (enabling a model to answer its QA pair) and in what context it is stated (the same \emph{event} or another). To identify \emph{stating documents}, we retrieve candidates matching the question and containing the answer or an alias, then prompt an LLM to copy the supporting sentence and confirm the article explicitly states the answer for that occurrence (excluding previews or unverified claims). To assign \emph{event labels}, LLM~2 and Qwen 3.8 27B \citep{yang2025qwen3technicalreport} (LLM~3) independently judge whether similar document pairs cover the same event, a related development, or distinct events, with GPT-OSS 120B \citep{openai2025gptoss120bgptoss20bmodel} (LLM~4) resolving disagreements. Retaining facts with a stating document yields 206{,}891 facts and QA pairs across 4.3M documents ($\approx$4{,}000 facts/week). Exposure is skewed (median 12 documents per fact), and 87.2\% of facts span multiple event groups, confirming the need to track facts and events separately.

\subsection{Training \& evaluation settings}
\label{sec:training_setting}

We start from the open-sourced sequential Helium 6B checkpoints of \citet{pilchen2026understandingdatatemporalityimpact}\footnote{\href{https://huggingface.co/kyutai/Sequential_Helium_6B}{Sequential Helium 6B}} and continue training them on 2025 CC-News. Because they were pre-trained chronologically on data ending before 2025, every evaluated fact is new to them. We run preliminary experiments to select replay schedules, learning rates, and epoch counts. Because news data feature a specific format and topic distribution, fine-tuning on them exclusively risks degrading general model capabilities. We initially attempted to mitigate this by replaying pre-training data. However, this introduced confounding effects: pre-training data contain multiple outdated facts that contradict 2025 news. Consequently, we chose to train strictly on news data. To mitigate degradation without replay, we applied a constant learning rate of $10^{-4}$, matching the released checkpoints' cooled-down rate. Guided by validation performance on our target QA task, we train for 3~epochs per weekly set. Finally, to model learning and forgetting dynamics across continual/online settings, we extend the sequential methodology of \citet{pilchen2026understandingdatatemporalityimpact} to weekly news updates. This setup achieved the best trade-off, avoiding temporal conflicts, ensuring efficient training, and minimizing baseline degradation. After each training week, we evaluate all checkpoints across past and future weeks using 5-shot prompting in greedy decoding and normalized EM. In all Figures, shaded areas and error bars denote 95\% bootstrap confidence intervals over 500 resamples with replacement per evaluation point.

\section{Training on news data sequentially}
\label{sec:sequential_training}

Throughout the analysis, we study what drives the model to learn new facts and to retain them during continual pre-training (CPT). Training proceeds week by week: the week-$t$ checkpoint has seen the news of weeks 1 to $t$, three epochs per week. We also save a checkpoint after each epoch. A question counts as answered when the greedy answer matches the gold answer or an aliases after normalization (EM). We call $w_L$ the last week in which a document states a fact; after $w_L$, the model does not see any stating document for this fact. 
Exact Match on that fact is usually highest at $w_L$. A fact is \emph{learned} when it is answered at its $w_L$ checkpoint. \emph{Retention at $+k$} tests whether it is still answered $k$ weeks after $w_L$. For a group of learned facts, retention at $+k$ is the share still answered $k$ weeks later. Because QA pairs are generated week by week while $w_L$ depends on later restatements, facts are less evenly spread across last stating weeks ($w_L$) than across question weeks (App.~\ref{app:qa-composition}).


\begin{figure}[t]
    \centering
    \includegraphics[trim=0cm 0.1cm 0cm 0cm, clip,width=0.86\linewidth]{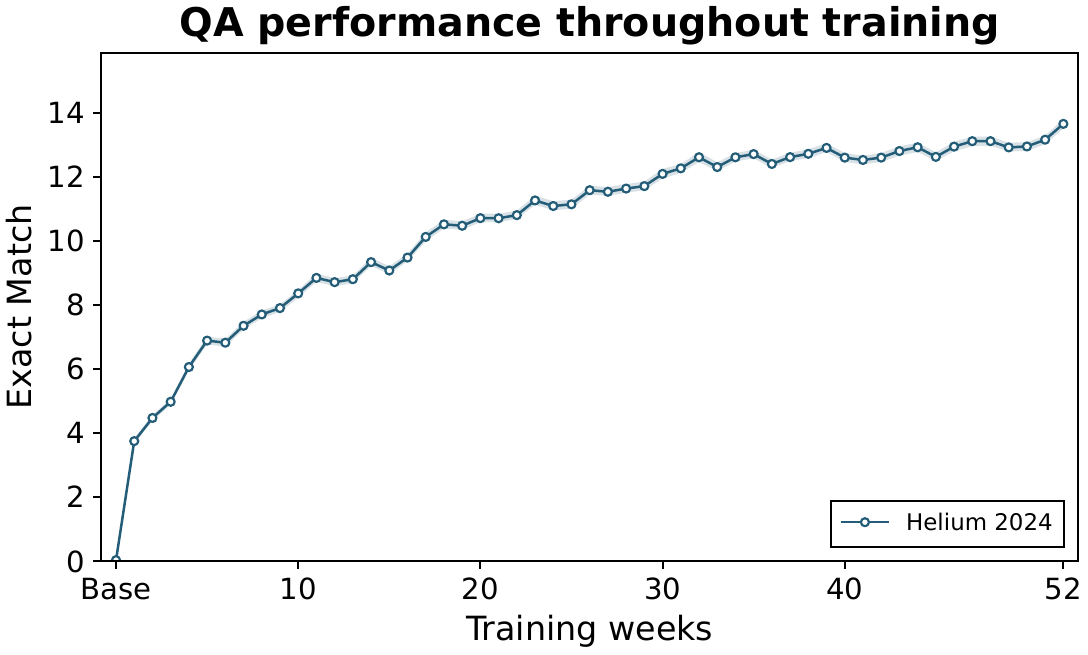}
    \caption{Evaluation of our weekly checkpoints using the average Exact Match on the QA task with all questions from all weeks.}
    \label{fig:qa-vs-context}
    \vspace{-1em}
\end{figure}

In \figref{fig:qa-vs-context}, we monitor improvements on the downstream QA task when evaluated on the facts of the 52 weeks of 2025 news. By construction, the base checkpoint achieves zero Exact Match on the filtered QA set. It swiftly increases up to $12\%$ around week 30.
After this point,  performance improvements continue at a much slower rate.

\begin{figure}[!ht]
    \centering
    \includegraphics[trim=0cm 0.1cm 0cm 0cm, clip,width=0.86\linewidth]{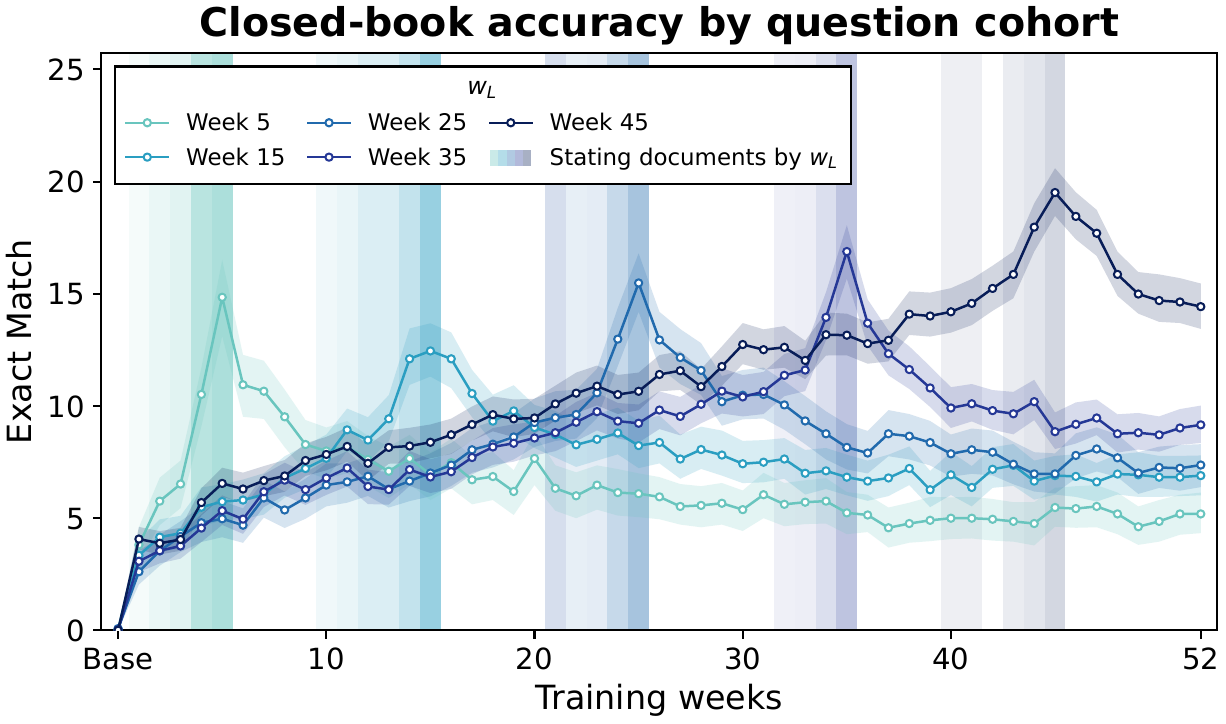}
    \caption{Evaluation of our weekly checkpoints using Exact Match averaged over subsets of QA pairs associated with different $w_L$. Shaded bands mark the weeks containing stating documents, with the intensity of the shade reflecting document density.}
    \label{fig:qa-vs-context-cohorts}
\end{figure}

To understand this plateau, we group questions by $w_L$ (\figref{fig:qa-vs-context-cohorts}). Each group follows the same pattern: accuracy rises in the weeks before $w_L$, is highest when the model trains on this week's data, and declines afterwards, once the fact stops appearing in the data. We therefore split training into two phases for each fact. In the \emph{learning phase}, the model is exposed to the fact and accuracy rises. In the \emph{forgetting phase}, the fact no longer appears and accuracy decays. These opposing dynamics explain the plateau: during weeks 26--52, gains on active facts (+0.25 percentage points per week) are increasingly offset by losses on older facts, leaving only 0.09 points of net improvement (App.~\ref{app:agg_acc_plateau}).

\figref{fig:qa-vs-context-cohorts} shows a steep increase in performance on the questions of a given week when the model is trained on the corresponding documents. Accuracy also rises before $w_L$: most facts are already stated in earlier weeks (shaded bands in \figref{fig:qa-vs-context-cohorts}), and related articles can mention the answer before the fact itself.
Once the fact are no longer reported, performance on these questions decreases. This drop has two main causes: either the underlying facts are updated over time, or the model can no longer recall them. Learning and forgetting are not identical from one training week to the next (App.~\ref{app:perf-across-weeks}, \figsref{fig:app_peak}{fig:app_later}). On average over $w_L$, about 15\% of facts are learned and their retention is about 60\% at $+1$ and 30\% at $+20$, with the same curve shape throughout. Facts with later $w_L$ are learned slightly better and forgotten slightly less. Since a fact's $w_L$ is the last week that states it, late weeks collect every fact whose story is still running. These facts are also stated by more documents. The median number of stating documents grows from 4 at $w_L$~1 to 8 at week~20 and 12 at week~40. News also builds up knowledge. A story returns week after week, so a fact with late $w_L$ has usually been surrounded by related content for several weeks. This could explain why the model learns slightly more facts later in the year, though the difference stays small. In the rest of the analysis, we therefore pool facts across $w_L$ while always comparing outcomes within the same $w_L$ cohort. This gradual buildup over the year therefore cannot explain the effects we report.

\begin{takeaway}
Because facts are learned while in the news and forgotten once coverage stops, overall accuracy plateaus as acquisition balances forgetting.
\end{takeaway}

\section{Learning \& Forgetting}
\subsection{What makes a fact learnable?}

We focus on how data exposure drives fact acquisition. Facts differ widely in how often they are reported, with stating articles ranging from $1$ to over $100$. We define \emph{fact exposure} as the number of stating documents seen by the end of $w_L$. As expected, more documents lead to better learning: the model learns twice as many facts when stated in 18 or more documents as when stated in 8 or fewer (Tab.~\ref{tab:em-events}). Prior work shows that how often a fact appears in pre-training data predicts whether a model knows it~\citep{kandpal2023longtail}, and that a fact is stored in an extractable way only when seen in diverse phrasings rather than repeated verbatim~\citep{chang2024largelanguagemodelsacquire}. News provides both forms of exposure: the same fact may be reported across different sources, in different words, and over days or weeks. How do the temporal spread and diversity of these reports affect learning?

\begin{table}[t]
\centering
\footnotesize
\setlength{\tabcolsep}{2.5pt}
\caption{Impact of the number of documents stating a fact and the events related to them (as in \figref{fig:testbed-hierarchy}) on factual acquisition. Subscripts: half-width of the 95\% bootstrap CI.}
\label{tab:em-events}
\newcommand{\ci}[2]{$#1_{\scriptscriptstyle\pm#2}$}
\begin{tabular}{lccccc}
\toprule
Stat. docs & 1--3 & 4--8 & 9--17 & 18--43 & 44+ \\
\midrule
Same event   & \ci{7.6}{0.6} & \ci{10.5}{0.6} & \ci{15.5}{0.7} & \ci{20.2}{1.0} & \ci{25.2}{1.5} \\
Diff.\ events & \ci{8.7}{0.7} & \ci{13.4}{0.6} & \ci{19.8}{0.9} & \ci{23.9}{1.0} & \ci{29.6}{1.6} \\
\bottomrule
\end{tabular}
\vspace{-1em}
\end{table}

Spreading the stating documents over two to four weeks instead of one matters much less than their number (see App.~\ref{app:doc_div}). For a fixed number of exposure weeks, adding more documents still improves learning. For a fixed number of stating documents, spreading them over two to four weeks instead of one changes little. Earlier documents can also compensate for having few in the final week.

\looseness=-1
What the stating documents cover also matters, not only how many there are. Using the event labels (\figref{fig:testbed-hierarchy}), we count the distinct
events fact's stating documents belong to. Within each bin of stating documents, we then split facts into halves at the same document count and $w_L$: documents that mostly repeat the same events, and documents spread over different events (Tab.~\ref{tab:em-events}). In every bin, facts stated across different events are learned
better, by 1.1 to 4.4 points of EM at $w_L$. The gap remains when events covered by a single document are ignored, and other diversity measure such as embedding similarity agree (App.~\ref{app:doc_div}). More distinct sources do not yield the same gains. When we partition facts by source count, the half covered by more sources is learned worse in every bin (by 0.6 to 4.4 points). At a fixed document count, many sources usually reflect a single major event republished at once, resulting in homogeneous texts across fewer weeks. Fewer sources typically indicate sustained coverage following new developments over time. This further strengthens our argument that diverse formulations of a fact drive better learning than repeated coverage of a single event.

\begin{takeaway}
Distinct events improve learning more than repeated coverage from different sources.
\end{takeaway}

\subsection{What happens when learning fails?}

The number and spread of stating documents shape which facts are learned, yet most facts are never learned. We consider the $80$k facts with $w_L$ ranging from 5 to 32, so that the $+20$ checkpoint exists for each of them. Of these, $55$k are never answered correctly at any checkpoint up to $w_L$. Yet, exposure still leaves a trace. For these facts, we sample 64 answers per question at temperature $0.7$ and call the most frequent answer at $w_L$ the model's \emph{favorite}. We then measure how much the favorite's share of samples has grown since the base checkpoint (Tab.~\ref{tab:favorite-matched}). The gain rises with the number of stating documents, from 15.7 points for facts with 1--3 documents to 26.6 for 44 or more. As a reference, we measure the same gain over the same checkpoints for facts not yet stated by then, with equal number of future stating documents: their favorite also strengthens but less in every bin. This additional strengthening is associated with exposure to stating documents. This distinguishes answer strengthening driven by exposure from factual learning. Repeated exposure to news reshapes the model's output distribution even when the model fails to acquire the fact. Instead of learning the fact, the model increasingly favors a single plausible but incorrect answer, reinforcing a hallucinated association. 

\begin{table}[t]
\centering
\caption{Share gain of $w_L$ favorite answer over the base checkpoint for never-learned facts (Ref.: facts unstated at the same checkpoint). The favorite is the gold answer in only 3.7\% of cases.}
\label{tab:favorite-matched}
\footnotesize
\setlength{\tabcolsep}{2.5pt}
\newcommand{\ci}[2]{$#1_{\scriptscriptstyle\pm#2}$}
\begin{tabular}{lccccc}
\toprule
Stat. docs & 1--3 & 4--8 & 9--17 & 18--43 & 44+ \\
\midrule
Gain & \ci{15.7}{0.2} & \ci{18.9}{0.3} & \ci{21.3}{0.4} & \ci{23.2}{0.5} & \ci{26.6}{1.0} \\
Ref. & \ci{13.4}{0.2} & \ci{14.9}{0.2} & \ci{16.4}{0.2} & \ci{18.4}{0.2} & \ci{22.1}{0.3} \\
\bottomrule
\end{tabular}
\end{table}


For instance, asked whom JD Vance called a ``dummy'' on X, the model increasingly favors Elon Musk over the correct Mehdi Hasan, and its greedy answer stays wrong throughout training. All 15 stating documents name Hasan, but 11 of them also name Musk, and across the 3.2M documents seen up to $w_L$, X co-occurs with Musk 68 times more often than with Hasan (32,350 vs.\ 476). The model learns this association rather than the fact. The pattern is common but not systematic: for 56\% of the 49K never-learned facts whose question names an entity and whose favorite is wrong, the favorite co-occurs with the question's entities in more training documents than the gold answer does.

\begin{takeaway}
Repeated exposure does not necessarily lead to factual learning: when the correct fact is not acquired, training can instead reinforce a plausible but incorrect answer associated with the question.
\end{takeaway}

\subsection{What makes acquired factual knowledge persist?}

\begin{figure}[t]
    \centering
    \includegraphics[width=0.9\linewidth]{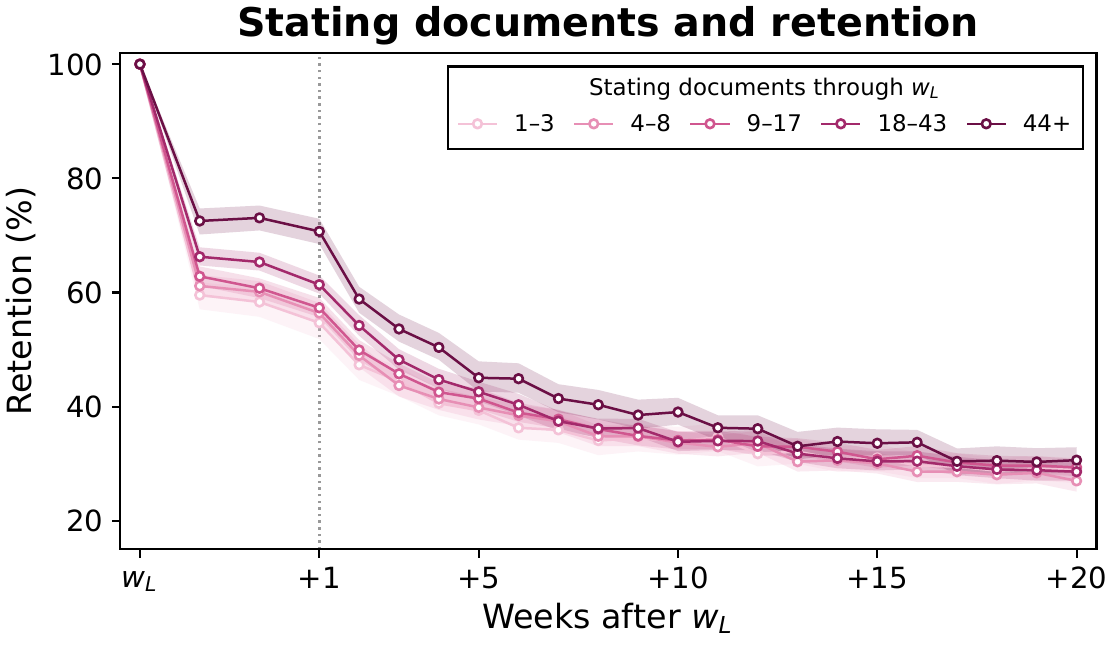}
    \caption{Retention of learned facts by stating documents.}
    \label{fig:doc-exposure-forgetting}
    \vspace{-1em}
\end{figure}

Retention is largely decoupled from the exposure that drove learning. \figref{fig:doc-exposure-forgetting} shows that facts stated by more documents are better retained shortly after $w_L$, but this gap shrinks over the following weeks, and by $+20$ weeks retention is nearly the same in every bin (about 30\%). Document volume thus raises the chance that a fact is learned, but has little effect on its long-term retention. To control for differences in which facts are learned, we repeat the analysis after matching number of stating documents, answer type, base perplexity, and at $w_L$. The convergence persists after these controls (App.~\ref{app:controlled_retention}). The same holds in contextual QA, where the question follows a stating-document passage with the answer removed. Only one in eight forgotten closed-book facts is recovered with the passage, suggesting forgetting is not merely a cueing failure (App.~\ref{app:ctx_qa}).

\begin{figure}[t]
    \centering
    \includegraphics[trim=0cm 0.1cm 0cm 0cm, clip,width=0.9\linewidth]{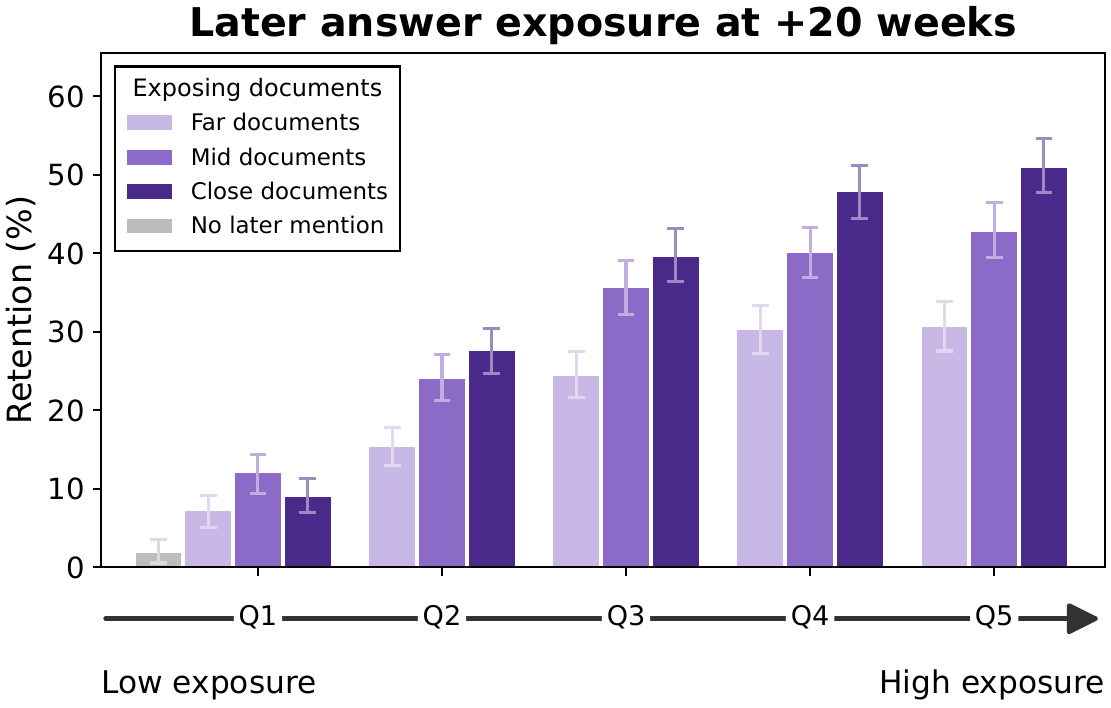}
    \caption{Retention at $+20$ of learned facts: documents in weeks $+1$ to $+20$ that mention the answer without stating the fact. Facts with no such document (grey) fall in the bottom quintile. Within each quintile, the other facts are split into thirds (far, mid, close) by the mean cosine similarity between the fact's embedding and those of its exposing documents.}
    \label{fig:exposure-answer-closeness}
    \vspace{-2em}
\end{figure}

By contrast, later mentions of the answer entity strongly predict retention (\figref{fig:exposure-answer-closeness}). We scan every training document for answer-entity aliases, have a language-model judge confirm each candidate (document, entity) pair, and define answer exposure as the number of documents in weeks $+1$ to $+20$ that mention the answer without stating the fact. Facts in the top quintile of this exposure have $5.0\times$ higher retention than those in the bottom quintile at $+20$ ($41.5\%$ vs. $8.3\%$), and facts whose answer is never mentioned again retain only $1.9\%$. To test whether frequent entities are merely guessed more often, we compute a \emph{guess rate}: accuracy on not-yet-stated facts sharing the same answer (App.~\ref{app:guess_baseline}), isolating guessing without memory. Across the 30\% of learned facts with this baseline, top-quintile retention exceeds the guess rate by 19–27 percentage points, showing this gain reflects memory rather than answer frequency alone.

Retention also depends on what these documents are about. We embed the question and each exposing document with the same text-embedding model and take their cosine similarity, averaged over the fact's exposing documents: a high value means the documents mention the answer in a context close to the question. Within each exposure quintile, we split facts into thirds by this closeness (\figref{fig:exposure-answer-closeness}). From the second quintile on, retention rises steadily from far to close documents, reaching $51.0\%$ for close documents in the top quintile against $30.7\%$ for far ones, a gap that remains, though smaller (27 vs.\ 19 points above the guess rate), once the guess rate is subtracted. These close documents do not restate the fact: our stating-document judge, re-run on 1{,}510 of them from the top quintile, flags none as stating it, while it flags 298 of 300 known stating documents again. They mostly name the entity in a related context. 

\begin{figure}[t]
    \centering
    \includegraphics[trim=0cm 0.1cm 0cm 0cm, clip,width=0.9\linewidth]{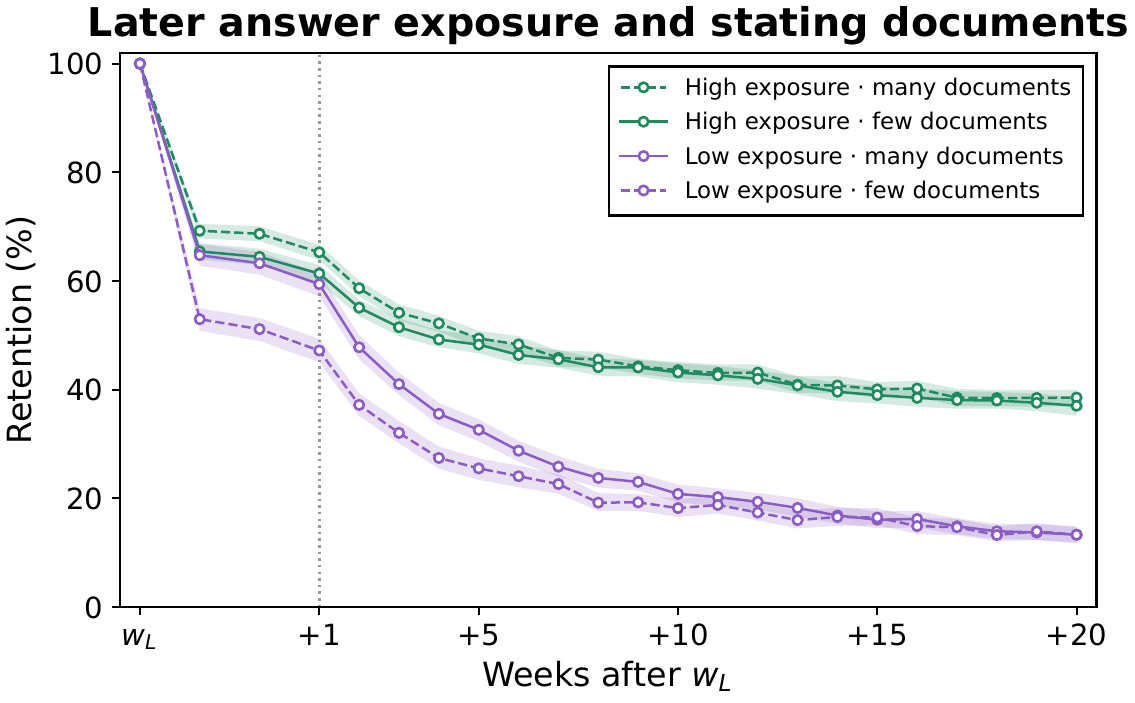}
    \caption{Retention of learned facts by later answer exposure and number of stating documents.}
    \label{fig:competing-exposure-forgetting}
    \vspace{-1em}
\end{figure}

We further analyze how initial fact exposure and later answer exposure interact. \figref{fig:competing-exposure-forgetting} compares retention across their exposure levels. During the first week, both contribute similarly to retention, and combining high initial exposure with frequent later answer mentions yields the highest retention. This balance shifts rapidly: after five weeks, later entity exposure becomes the strongest predictor of retention. This suggests a natural form of data replay: as the news cycle revisits related topics, the model encounters the same entities in contexts close to the original fact, resembling explicit replay used to mitigate forgetting in CPT.

\begin{figure}[!ht]
    \centering
    \includegraphics[trim=0cm 0.1cm 0cm 0cm, clip,width=0.9\linewidth]{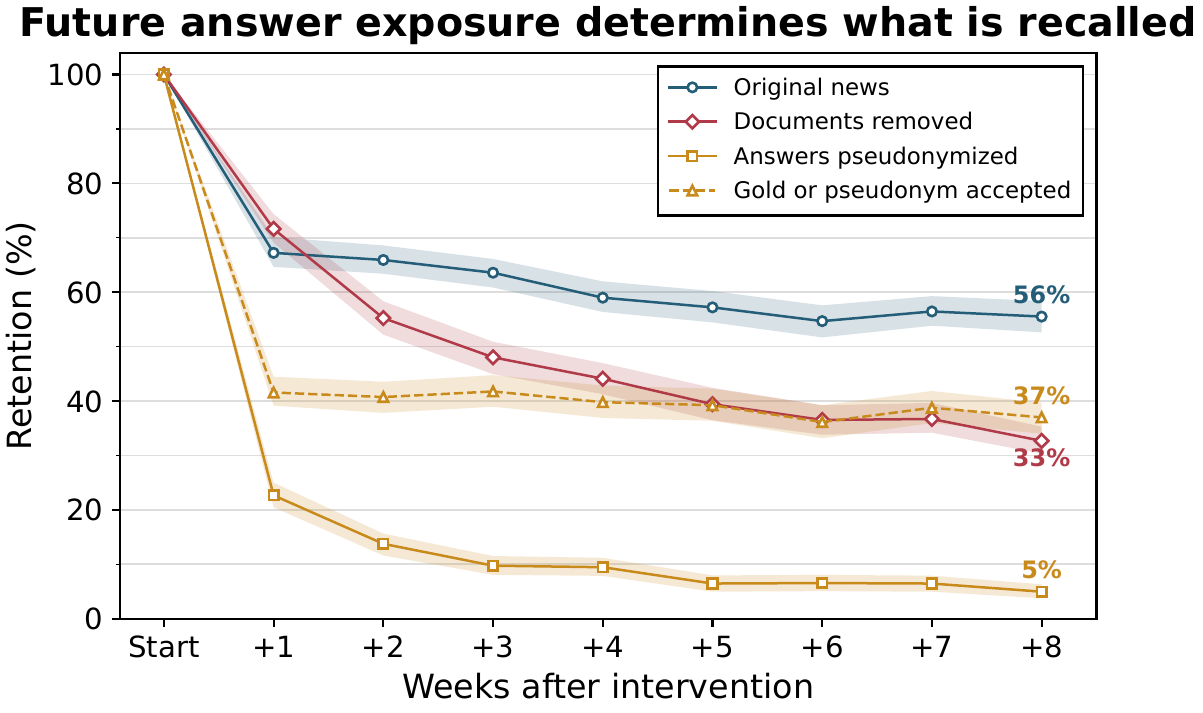}
    \caption{Later answer exposure shapes factual recall. Removing entity mentions reduces retention, while replacing them with pseudonyms redirects recall toward the new names.}
    \label{fig:causal_mask_main}
    \vspace{-1em}
\end{figure}

To test the role of later entity exposure, we fork the run at week 30 and train for eight more weeks with the same number of steps (\figref{fig:causal_mask_main}). We evaluate the 1,109 facts learned by week 30 and never restated afterwards; 1,068 of them have their answer mentioned during these weeks. For these facts, removing every document that names their answer lowers retention from 56\% to 33\%. This removal, however, discards much of the surrounding news. We therefore keep the same documents, order and steps, and replace every mention of these entities with a stable pseudonym (e.g., \emph{Friedrich Merz} $\mapsto$ {\small\texttt{ENTITY\_881}}). Retention under the real name then falls to 5\%, while the 41 facts whose answers are never mentioned are unaffected. Yet 37\% of the facts are still answered with either the real name or their own pseudonym. Given the real name, the model also returns the right pseudonym for 22\% of the entities. The context around each mention is enough to link the two names, and this link helps retention. Counting the pseudonym as correct, retention stays nearly flat, like the original curve, apart from an initial drop possibly due to failed mappings, whereas under removal it declines steadily. Retention is thus driven by later exposure to the answer entity and its context; renaming the entity only redirects recall toward the pseudonym (App.~\ref{app:causal-forget}).

\begin{takeaway}
Initial exposure determines whether a fact is learned, but its retention depends far more on later mentions of the answer, especially in related contexts, even without explicit restatement of the fact.
\end{takeaway}

\section{Generalization to other settings}

\subsection{Pre-trained models}

\begin{figure*}[t]
    \centering
    \includegraphics[trim=0cm 0.1cm 0cm 1.2cm, clip,width=0.9\linewidth]{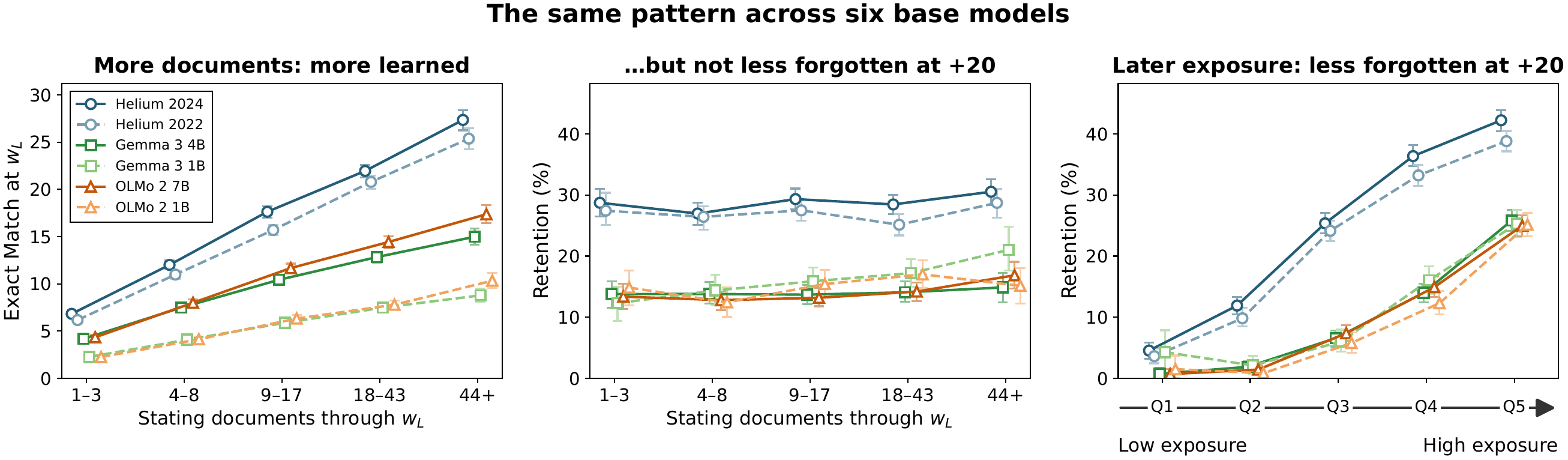}
    \caption{Learning and forgetting across six base models. \textbf{Left:} Exact Match at $w_L$ by number of stating documents.
    \textbf{Middle:} retention at $+20$ weeks of learned facts, by number of stating documents. \textbf{Right:} the same retention by quintile
    of later answer exposure in weeks $+1$ to $+20$ after $w_L$, with quintiles over all facts. Dashed: the smaller model of each family, or the 2022 Helium
    checkpoint.}
    \label{fig:other-models}
\end{figure*}

Our base checkpoints were pre-trained on chronologically sorted Common Crawl. This allows strict temporal control but introduces a known recency bias~\citep{pilchen2026understandingdatatemporalityimpact}. To check that our findings are not specific to this sequential training, we repeat them across model families and sizes.  We selected Gemma~3 (1B \& 4B)~\citep{gemmateam2025gemma3technicalreport} with an Aug. 2024 knowledge cut-off, and OLMo~2 (1B \& 7B)~\citep{olmo20252olmo2furious} with a Dec. 2023 cut-off. Finally, we include a sequential Helium~6B checkpoint with a 2022 cut-off, to test how the gap between a model's base knowledge and the new facts affects learning and forgetting. All models follow the training of \cref{sec:training_setting}.

We summarize these experiments in \figref{fig:other-models} and the main findings hold across all six models. First, learning grows with the
number of stating documents for every model: Exact Match at $w_L$ is 3.6 to 4.6 times higher with 44 or more stating
documents than with 1--3. Second, once a fact is learned, its number of stating documents barely changes how long it is
retained. For the four larger models, retention at $+20$ weeks varies by at most 4 points across bins, only the 1B models
show a mild upward trend. Third, later exposure remains decisive. For every model, retention at $+20$ weeks rises steadily with later answer exposure, reaching about 25\% in the top quintile for Gemma and OLMo and about 40\% for Helium, against at most about 5\% in the bottom quintile. Here quintiles are formed over all facts rather than over each model's learned facts, so the bottom quintile holds facts whose answer is almost never mentioned again; its retention is therefore lower than in \figref{fig:exposure-answer-closeness}.

Models differ mainly in accuracy, not in trends. Helium learns and retains the most. The 2024 checkpoint reaches 14.7\% Exact Match at $w_L$, against 8.7--9.6\% for Gemma~3~4B and OLMo~2~7B. Its learned facts are also retained about twice as well at $+20$ (around 28\% against 13--17\%). Model size mainly affects learning. The 1B models reach about half the Exact Match at $w_L$ of their larger counterparts (e.g., 4.9\% vs.\ 8.7\% for Gemma), yet retain their learned facts about as well, with nearly identical retention in the top exposure quintile. These trends persist across pre-training cutoffs. The 2022 Helium checkpoint learns slightly less than the 2024 one (1 point lower) and retains less (4.3 points lower in the top exposure quintile), but follows the same trends. Helium's advantage may reflect differences in pre-training and hyperparameter tuning.

\begin{takeaway}
Across model families, sizes, and pre-training cutoffs, exposure has a consistent role.
\end{takeaway}

\subsection{One epoch continual training}

To isolate the role of data repetition in continual learning, we train a second model that sees each week of news once instead of thrice from the 2024 Helium 6B checkpoint and sees the same documents in the same order, so the 1-epoch run trains on $3\times$ fewer tokens per week. Both runs reach about the same overall QA performance at the end of the year (\figref{fig:x1_2026}). Per question, however, a single pass learns less: at $w_L$, questions of week 5 gain 5 Exact Match points with 3 epochs, and questions of week 25 gain 2.1 (\figref{fig:e3a_epochs_cohorts_weeks}). This advantage is gone by the end of the year, so, counted in weeks, the 1-epoch model forgets less. But a week is not the same amount of training in both runs: the 1-epoch model needs 20 weeks to see the tokens the 3-epoch model sees in about 7. This lets us ask what drives forgetting. If later news erased facts by updating them, forgetting would follow the amount of news seen after $w_L$. Counted in training tokens instead, both runs forget at nearly the same rate (\figref{fig:e8_epochs_tokenlag}). After 4.8B tokens, the 3-epoch model still answers 39.9\% of its learned facts and the 1-epoch model 43.0\%. Although the one-epoch run forgets more slowly when measured in calendar weeks, the two runs exhibit similar retention trajectories when aligned by training tokens consumed after $w_L$. This suggests that the amount of subsequent training is a determinant of forgetting, in addition to the composition of the data encountered.

To follow facts beyond 20 weeks, we continue the 1-epoch run on weeks of 2026 CC-News (Jan. to Oct.) and keep evaluating it on the 2025 questions, up to 84 weeks after each fact's $w_L$. Exact Match on the 2025 questions drops from 14.0\% to 11.3\% (\figref{fig:x1_2026}). Forgetting slows down after about 20 weeks but does not stop. Facts with $w_L$ in weeks 5--12 keep 39\% of what they learned at $w_L+20$ and still 29\% at $w_L+84$ (\figref{fig:x3_2026}). Only 11\% are restated in 2026; excluding them still yields 28\% retention at $+84$. Facts that survive the first months are much more stable, yet keep slowly fading away. 

\begin{takeaway}
 Facts that survive the first months remain substantially more stable over longer horizons.
\end{takeaway}

\section{Related Work}
\label{sec:related-work}

\myparag{Continual pre-training.}
Industry practice still largely retrains LLMs from scratch on refreshed data \citep{mistralai2026mistrallarge4}, motivating cheaper continual alternatives. Learning-rate re-warming, re-decaying and replay can match retraining on loss and aggregate benchmarks \citep{ibrahim2024simplescalablestrategiescontinually}; gradient alignment helps under language shifts \citep{abbes2025revisitingreplaygradientalignment}, while self-distillation reduces forgetting during sequential fine-tuning \citep{shenfeld2026selfdistillationenablescontinuallearning}. Yet preserving prior capabilities does not ensure factual acquisition: \citet{harrington2026doescontinuallearningrequire} distinguish domain adaptation from factual updates, and \citet{mousavi2026doeslossoptimizationactually} observe unstable factual learning despite decreasing loss.

\myparag{Controlled training studies.}
Synthetic testbeds isolate how training conditions shape knowledge \citep{AllenZhu-icml2024-tutorial}. Injecting facts during pre-training, \citet{chang2024largelanguagemodelsacquire} show that exposure raises answer probability before later updates erode it along a power law. \citet{zucchet2025languagemodelslearnfacts} find distribution-dependent learning phases and sharp acquisition thresholds attributed to capacity allocation. \citet{morris2025languagemodelsmemorize} separate memorization from generalization to estimate storage capacity, while FictionalQA distinguishes factual from verbatim memorization \citep{kirchenbauer2026fictionalqadatasetstudyingmemorization}. Prior knowledge also matters: relevance to known facts facilitates knowledge-circuit formation \citep{ou2025llmsacquirenewknowledge}, while declining memory-source diversity weakens learning and retention \citep{kim2025knowledgeentropydecaylanguage, lin2025learningfactsscaleactive}. Such control enables precise analyses, but synthetic facts are often isolated and presented on designed schedules. Real news instead contains varied restatements, indirect mentions and overlapping events.

\myparag{Learning from temporally ordered data.}
Language models degrade on newer text \citep{lazaridou2021mindgapassessingtemporal} and answer time-sensitive questions with outdated facts \citep{Dhingra_2022}. Continual Knowledge Learning evaluates acquisition, updating and preservation of facts \citep{jang2022continualknowledgelearninglanguage}. TemporalWiki trains on differences between Wikipedia snapshots \citep{jang2023temporalwikilifelongbenchmarktraining}, while StreamingQA compares incremental training with retrieval on 14 years of news \citep{liška2022streamingqabenchmarkadaptationnew}. TiC-LM shows that learning-rate schedules and replay approach retraining at lower cost on Common Crawl snapshots \citep{li2025ticlm}. KairosQA finds that chronological pre-training improves factual freshness over shuffled training \citep{pilchen2026understandingdatatemporalityimpact}. These works study factual updating or compare training regimes, but do not link evaluated facts to their stating documents. Our testbed provides this link, letting us trace learning and forgetting to the data seen during training.

\section{Limitations \& Conclusions}

Studies of factual learning and forgetting often rely on synthetic data, which provides control but misses how facts interact in real text. We instead train models week by week on a year of 2025 news and evaluate 206K facts linked to their stating articles and events. Facts are more likely to be learned when stated across many documents and diverse events. Initial exposure strongly improves acquisition, but has little association with long-term retention once a fact is learned. Instead, later answer mentions, especially in related contexts, strongly predict retention. Removing these mentions reduces recall, while replacing answer entities with pseudonyms redirects recall toward the new names (\figref{fig:causal_mask_main}). Repeated exposure can also reinforce plausible but incorrect answers when the fact is not learned. These patterns hold across Helium, Gemma 3 and OLMo 2 at several sizes. Our training setup is deliberately controlled: a constant learning rate and no replay help isolate the role of data exposure, but practical continual pre-training is less constrained. 
Our findings suggest that preserving knowledge depends as much on what a model sees after learning a fact as on what taught it. Rather than replaying entire historical documents, future strategies could target relevant entities and contexts. We release the code to get the training set, the annotations and the QA set to enable such studies at the fact level.

\section*{Acknowledgements}
This project was funded in part by Iliad Group, CMA CGM Group and Schmidt Sciences. It was also supported by a government grant administered by the National Research Agency (ANR) under the France 2030 program, grant number ANR-23-IACL-0006, ANR-23-IACL-0007, and by grants ANR-22-CPJ2-0036-01 and ANR-25-CE23-2059.

\section*{AI Disclosure Statement}

The authors used generative AI coding assistants (Claude \citep{anthropic2026claudeopus55} and Codex \citep{openai2026gpt6astra}) for three
tasks. First, they helped write the code of our evaluation experiments. Second,
they helped speed up our LLM evaluation pipeline. Third, they helped design the
dataset creation pipeline by assessing the quality of subsets of the generated
question--answer pairs; these assessments informed our filtering choices. All
AI-generated code was tested by the authors, and all quality
assessments were checked by the authors before they shaped design decisions.
These assistants were not used to formulate research questions or interpret
results.

Separately, LLMs are part of the research methodology itself. They generate the
QA pairs, filter them for quality, verify which training documents
state each fact, label event relations between documents, and confirm answer
mentions. These models (DeepSeek V4 Flash, Gemma 4, Qwen 3.8 and GPT-OSS) and
their roles are described in \cref{sec:testbed} and \cref{sec:appendix-testbed}.
We validated their outputs with independent judges, adjudication of
disagreements, and re-verification checks (Claude Opus 5 \& 5.5). The authors take full responsibility
for all results and claims in this paper.

\section*{Impact Statement}   
This paper presents work whose goal is to advance the field of Machine
Learning. There are many potential societal consequences of our work, none
which we feel must be specifically highlighted here.



\bibliography{submission}
\bibliographystyle{icml2027}

\appendix
\onecolumn

\section{Dataset Construction}
\label{sec:appendix-testbed}

Both the QA set and the labeled training corpus are built from the same source: the 2025 snapshot of Common Crawl News. We discard documents shorter than 500 or longer than 1{,}000{,}000 characters, and remove articles from financial news sources, whose content is dominated by daily market figures rather than lasting factual knowledge. Questions are generated only from documents of this filtered corpus, so every evaluated fact can be traced back to the training data the
model actually sees.

\label{sec:appendix-data-preprocessing}
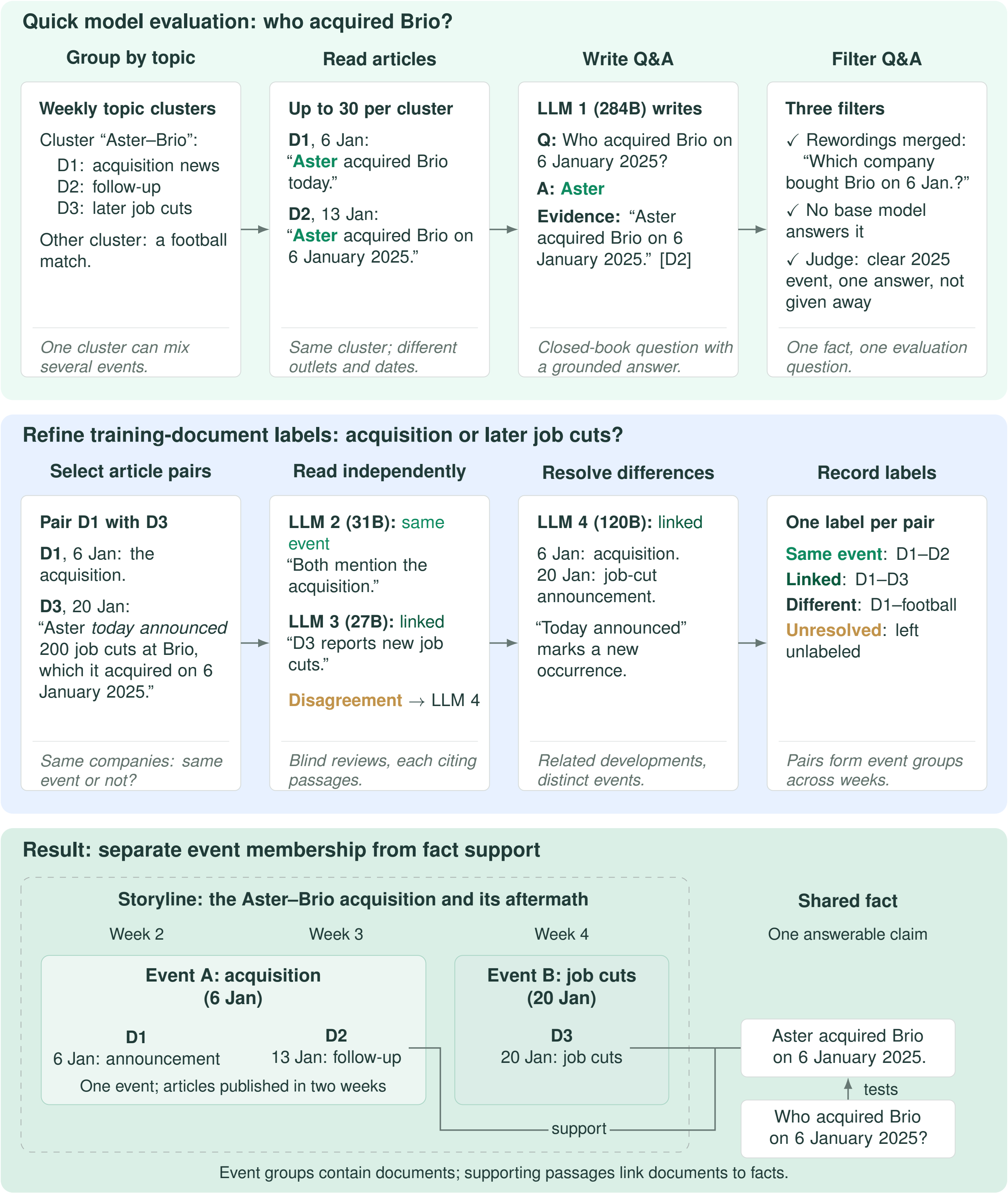
\begin{figure*}[p]
\centering
\scalebox{0.95}{\begin{tikzpicture}[x=1cm,y=1cm,
  exhead/.style={font=\sffamily\bfseries\fontsize{10}{12}\selectfont,text=exink,anchor=west},
  exstep/.style={font=\sffamily\bfseries\fontsize{9}{11}\selectfont,text=exink,align=center},
  extext/.style={font={\sffamily\fontsize{8.5}{10.5}\selectfont\hyphenpenalty=10000\exhyphenpenalty=10000},text=exink,align=left},
  extake/.style={font={\sffamily\itshape\fontsize{8}{9.5}\selectfont\hyphenpenalty=10000\exhyphenpenalty=10000},text=muted,align=left,anchor=north west,text width=3.38cm},
  exflow/.style={-{Latex[length=2mm]},draw=exarrow,line width=.7pt},
  exline/.style={draw=exarrow,line width=.7pt},
  exbox/.style={fill=white,draw=exink!18,rounded corners=3pt},
  exsmall/.style={font=\sffamily\fontsize{8}{10}\selectfont,text=exink,align=center}]
\providecommand{\exans}[1]{\textcolor{mintdark}{\textbf{#1}}}
\path[use as bounding box](0,.05) rectangle (17.4,-20.65);

\fill[mintpale,rounded corners=6pt](0,0) rectangle (17.4,-6.9);
\node[exhead] at (.25,-.38){Quick model evaluation: who acquired Brio?};
\foreach \x/\t in {2.25/Group by topic,6.55/Read articles,10.85/Write Q\&A,15.15/Filter Q\&A}{\node[exstep] at (\x,-1){\t};}
\foreach \x in {.35,4.65,8.95,13.25}{
  \path[exbox](\x,-1.4) rectangle +(3.8,-5.1);
  \draw[exink!12](\x+.2,-5.65)--(\x+3.6,-5.65);}
\foreach \a/\b in {4.15/4.65,8.45/8.95,12.75/13.25}{\draw[exflow](\a,-3.95)--(\b,-3.95);}
\node[extext,anchor=north west,text width=3.38cm] at (.55,-1.62){
\textbf{Weekly topic clusters}\\[5pt]
Cluster ``Aster--Brio'':\\[2pt]
\quad D1: acquisition news\\
\quad D2: follow-up\\
\quad D3: later job cuts\\[5pt]
Other cluster: a football match.};
\node[extake] at (.55,-5.75){One cluster can mix several events.};
\node[extext,anchor=north west,text width=3.38cm] at (4.85,-1.62){
\textbf{Up to 30 per cluster}\\[5pt]
\textbf{D1}, 6 Jan:\\
``\exans{Aster} acquired Brio today.''\\[5pt]
\textbf{D2}, 13 Jan:\\
``\exans{Aster} acquired Brio on 6 January 2025.''};
\node[extake] at (4.85,-5.75){Same cluster; different outlets and dates.};
\node[extext,anchor=north west,text width=3.38cm] at (9.15,-1.62){
\textbf{LLM 1 (284B) writes}\\[5pt]
\textbf{Q:} Who acquired Brio on 6 January 2025?\\[3pt]
\textbf{A:} \exans{Aster}\\[3pt]
\textbf{Evidence:} ``Aster acquired Brio on 6 January 2025.'' [D2]};
\node[extake] at (9.15,-5.75){Closed-book question with a grounded answer.};
\node[extext,anchor=north west,text width=3.38cm] at (13.45,-1.62){
\textbf{Three filters}\\[5pt]
$\checkmark$ Rewordings merged:\\
\quad ``Which company bought Brio on 6 Jan.?''\\[3pt]
$\checkmark$ No base model answers it\\[3pt]
$\checkmark$ Judge: clear 2025 event, one answer, not given away};
\node[extake] at (13.45,-5.75){One fact, one evaluation question.};

\fill[bluepale,rounded corners=6pt](0,-7.15) rectangle (17.4,-14.05);
\node[exhead] at (.25,-7.53){Refine training-document labels: acquisition or later job cuts?};
\foreach \x/\t in {2.25/Select article pairs,6.55/Read independently,10.85/Resolve differences,15.15/Record labels}{\node[exstep] at (\x,-8.15){\t};}
\foreach \x in {.35,4.65,8.95,13.25}{
  \path[exbox](\x,-8.55) rectangle +(3.8,-5.1);
  \draw[exink!12](\x+.2,-12.8)--(\x+3.6,-12.8);}
\foreach \a/\b in {4.15/4.65,8.45/8.95,12.75/13.25}{\draw[exflow](\a,-11.1)--(\b,-11.1);}
\node[extext,anchor=north west,text width=3.38cm] at (.55,-8.77){
\textbf{Pair D1 with D3}\\[5pt]
\textbf{D1}, 6 Jan: the acquisition.\\[5pt]
\textbf{D3}, 20 Jan:\\
``Aster \emph{today announced} 200 job cuts at Brio, which it acquired on 6 January 2025.''};
\node[extake] at (.55,-12.9){Same companies: same event or not?};
\node[extext,anchor=north west,text width=3.38cm] at (4.85,-8.77){
\textbf{LLM 2 (31B):} \textcolor{green}{same event}\\
``Both mention the acquisition.''\\[7pt]
\textbf{LLM 3 (27B):} \textcolor{blue}{linked}\\
``D3 reports new job cuts.''\\[7pt]
\textcolor{amber}{\textbf{Disagreement}} $\rightarrow$ LLM 4};
\node[extake] at (4.85,-12.9){Blind reviews, each citing passages.};
\node[extext,anchor=north west,text width=3.38cm] at (9.15,-8.77){
\textbf{LLM 4 (120B):} \textcolor{blue}{linked}\\[5pt]
6 Jan: acquisition.\\
20 Jan: job-cut announcement.\\[5pt]
``Today announced'' marks a new occurrence.};
\node[extake] at (9.15,-12.9){Related developments, distinct events.};
\node[extext,anchor=north west,text width=3.38cm] at (13.45,-8.77){
\textbf{One label per pair}\\[5pt]
\textcolor{green}{\textbf{Same event}}: D1--D2\\[2pt]
\textcolor{blue}{\textbf{Linked}}: D1--D3\\[2pt]
\textbf{Different}: D1--football\\[2pt]
\textcolor{amber}{\textbf{Unresolved}}: left unlabeled};
\node[extake] at (13.45,-12.9){Pairs form event groups across weeks.};

\fill[deepmintpale,rounded corners=6pt](0,-14.3) rectangle (17.4,-20.6);
\node[exhead] at (.25,-14.7){Result: separate event membership from fact support};
\draw[draw=exarrow!55,dashed,rounded corners=5pt](.35,-15.15) rectangle (11.9,-19.9);
\node[exstep] at (6.1,-15.55){Storyline: the Aster--Brio acquisition and its aftermath};
\foreach \x/\w in {2.35/2,5.8/3,9.7/4}{\node[exsmall] at (\x,-16.13){Week \w};}
\path[fill=mintdark!8,draw=mintdark!35,rounded corners=4pt](.7,-16.5) rectangle (7.35,-19.08);
\path[fill=mintdark!15,draw=mintdark!35,rounded corners=4pt](7.85,-16.5) rectangle (11.55,-19.08);
\node[exstep,anchor=north] at (4.02,-16.6){Event A: acquisition\\(6 Jan)};
\node[exstep,anchor=north] at (9.7,-16.6){Event B: job cuts\\(20 Jan)};
\node[extext,align=center] (d1) at (2.35,-18.1){\textbf{D1}\\6 Jan: announcement};
\node[extext,align=center] (d2) at (5.8,-18.1){\textbf{D2}\\13 Jan: follow-up};
\node[extext,align=center] (d3) at (9.7,-18.1){\textbf{D3}\\20 Jan: job cuts};
\node[exsmall] at (4.02,-18.78){One event; articles published in two weeks};
\draw[exline](d2.east)--(7.6,-18.1)--(7.6,-19.52)--(12.35,-19.52)--(12.35,-18.1);
\draw[exline](d3.east)--(12.35,-18.1);
\draw[exflow](12.35,-18.1)--(13,-18.1);
\node[exsmall,fill=deepmintpale,inner sep=1.5pt] at (10,-19.52){support};
\node[exstep] at (14.65,-15.55){Shared fact};
\node[exsmall] at (14.65,-16.13){One answerable claim};
\node[exbox,extext,align=center,text width=3.35cm,inner sep=5pt] (fact) at (14.65,-18.1){Aster acquired Brio\\on 6 January 2025.};
\node[exbox,extext,align=center,text width=3.35cm,inner sep=5pt] (qa) at (14.65,-19.5){Who acquired Brio\\on 6 January 2025?};
\draw[exflow](qa.north)--(fact.south);
\node[exsmall,anchor=west] at (14.8,-18.82){tests};
\node[exsmall] at (8.7,-20.28){Event groups contain documents; supporting passages link documents to facts.};
\end{tikzpicture}}
\caption{\textbf{Overview of the generation/labelling pipeline with an example.} We first cluster articles by topic using ModernBERT and sample documents within each cluster to generate evidence-grounded question–answer (QA) pairs for quick model evaluation. We then refine training-document labels through independent pairwise reviews, resolving disagreements with a third model. The structure links event groups spanning multiple weeks, related events within a storyline, and facts supported by articles across events. Models in order: DeepSeek V4 Flash (284B), Gemma 4 (31B), Qwen 3.8 (27B), and GPT-OSS (120B).}
\label{fig:examples-testbed}
\end{figure*}

\subsection{Composition of the evaluation set}
\label{app:qa-composition}

\begin{table}[h]
\centering\small
\caption{Evaluation set construction.}
\label{tab:qa-funnel}
\begin{tabular}{lr}
\toprule
Step & Count \\
\midrule
Selected stories & 62{,}844 \\
Generated questions & 347{,}551 \\
Facts after merging repeated questions & 287{,}111 \\
\quad not answered closed-book by any base checkpoint & 238{,}564 \\
\quad passing the quality judge & 209{,}910 \\
\quad exported (108 flagged as defective) & 209{,}802 \\
\quad with $\geq 1$ stating document (\emph{evaluation set}) & \textbf{206{,}891} \\
\bottomrule
\end{tabular}
\end{table}

\paragraph{Construction.} Clusters are selected per week by clustering all the documents with ModernBERT:
all 31{,}644 clusters with at least 40 documents, plus 300 clusters per week from each of the 20--39 and 10--19 number of documents bins (15{,}600 each over the year). The 347{,}551 generated questions are merged into 287{,}111 facts. The closed-book
filter removes 17\% of them, and the quality filter a further 12\%. The last step keeps the facts with at least one stating document, which is 98.6\% of the exported facts.

\begin{table}[h]
\centering\small
\caption{Answer types in the evaluation set (39 recorded labels, including spelling variants).}
\label{tab:qa-types}
\begin{tabular}{lrr}
\toprule
Answer type & Facts & Share (\%) \\
\midrule
Person & 109{,}862 & 53.1 \\
Organization & 37{,}428 & 18.1 \\
Place & 22{,}109 & 10.7 \\
Sports team & 10{,}757 & 5.2 \\
Creative work, product, document & 14{,}910 & 7.2 \\
Other (34 further labels) & 11{,}825 & 5.7 \\
\bottomrule
\end{tabular}
\end{table}

\paragraph{Questions and answers.} Questions have a median of 17 words (95th percentile 24), and answers a median of
2 words, 15.3\% of answers are a single word. 68.7\% of pairs come with at least one alias (227{,}578 aliases in
total). Answers are mostly named entities (\cref{tab:qa-types}). 8.7\% of facts merge questions written in more than one
week: 13{,}975 in two weeks and 3{,}926 in three or more.

\begin{table}[h]
\centering\small
\caption{Facts by number of stating documents.}
\label{tab:qa-exposure}
\begin{tabular}{lrrrrr}
\toprule
Stating documents & 1 & 2--5 & 6--20 & 21--100 & 101+ \\
\midrule
Facts & 17{,}686 & 44{,}638 & 70{,}403 & 56{,}351 & 17{,}813 \\
Share (\%) & 8.5 & 21.6 & 34.0 & 27.2 & 8.6 \\
\bottomrule
\end{tabular}
\end{table}

\paragraph{Exposure.} The number of stating documents is heavy-tailed: the median is 12, the mean 47.9, the
90th percentile 87 and the 99th 578 (\cref{tab:qa-exposure}). 8.5\% of facts have a single stating document. We split
facts into five fixed approximately equal-sized bins by stating documents through $w_L$ (1--3, 4--8, 9--17, 18--43, 44+;
20.9, 20.0, 19.3, 20.0 and 19.9\% of facts) and use them in every figure. Exposure is also spread over time. 36.5\% of
facts are stated in a single week, 21.8\% in two, 19.0\% in three or four and 22.7\% in five or more.

\paragraph{$w_L$ week.} We define $w_L$ for a given fact as the last week in which a stating document appears. It differs
from the week the question was written in for 57.7\% of facts, which are stated again later (median 6 weeks later). Grouped
by question week, the set is balanced: 3{,}581 to 4{,}439 questions for weeks 2--52, and 2{,}284 for week~1, which covers
only five days. Grouped by $w_L$, it is less balanced. Week~52 collects 21{,}618 facts (10.4\%) because it closes every
fact still stated at the end of the year, while week~1 has 756. The forgetting analyses use $w_L$ in 5--32, which hold
between 2{,}097 and 3{,}623 facts each.

\subsection{Composition of the labeled training corpus}
\label{app:corpus-composition}

\paragraph{Corpus and stories.} The training corpus has 14{,}499{,}662 documents over the 365 days of 2025, a median of
279{,}747 per week. The smallest week is week~1 (137{,}911, five days) and the largest week~38 (331{,}909). The weekly
clustering forms 600{,}120 multi-document stories holding 57.9\% of documents; the other 6{,}105{,}048 documents remain
unclustered.

\paragraph{Stating documents.} 4{,}264{,}159 documents (29.4\% of the corpus) state at least one evaluated fact; 43.9\%
state a single fact (2.3 on average). Because our analyses compare facts by how many distinct events their stating documents cover, we
checked the event labels where they matter: rather than re-clustering the whole corpus, we drew document pairs that
state the same fact, together with their nearest neighbors in the corpus, and asked whether the two articles report
the same event, a related development of it, or a different event. Each pair was reviewed blind by two models from
different families, with a third model adjudicating disagreements. Groups were merged or split only when the pair
evidence was complete and consistent, and related developments were kept as explicit links between groups rather than
merged, so that follow-up coverage of a story is flagged without being folded into the original event.

\paragraph{Event labels.} The event labels partition the corpus into 8{,}847{,}238 event groups, several inside each story. 1{,}143{,}594 of them
contain several documents, and together they hold 46.9\% of the corpus (\cref{tab:event-sizes}). Only 37{,}020 groups span
more than one week. The event judges labeled 1{,}105{,}339 candidate document pairs. 76.5\% describe the same event, 6.2\%
related developments and 15.3\% unrelated events; the remaining 1.9\% stayed ambiguous and are left unlabeled.

\begin{table}[h]
\centering\small
\caption{Event groups by size.}
\label{tab:event-sizes}
\begin{tabular}{lrrrrr}
\toprule
Documents per group & 1 & 2--5 & 6--20 & 21--100 & 101+ \\
\midrule
Groups & 7{,}703{,}644 & 884{,}923 & 217{,}796 & 37{,}885 & 2{,}990 \\
Documents & 7{,}703{,}644 & 2{,}588{,}798 & 2{,}080{,}954 & 1{,}342{,}870 & 783{,}396 \\
\bottomrule
\end{tabular}
\end{table}

\paragraph{Facts across events.} A fact's stating documents fall in a median of 7 event groups (with a 90th percentile of 56 event groups).
Only 12.8\% of facts are stated within a single event group. This count is high partly because 49.2\% of stating
documents sit in single-document groups, each of which counts as its own group.

\begin{figure}[!ht]
    \centering
    \includegraphics[trim=0cm 0.1cm 0cm 0cm, clip,width=0.35\linewidth]{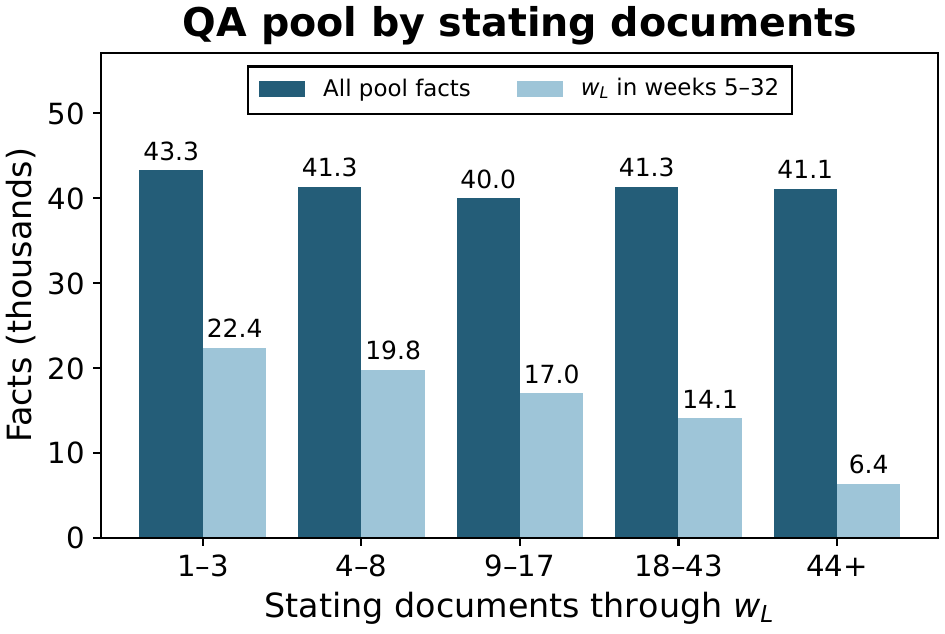}
    \caption{Facts per stating-document bin, in the whole pool (206{,}891) and among facts with $w_L$ in 5--32
    (79{,}577). Bins are equal on the pool and skewed towards few documents for early $w_L$.}
    \label{fig:app_pool}
\end{figure}

\subsection{Intrinsic news temporal bias}
\label{app:perf-across-weeks}

\begin{figure}[!ht]
\centering
\begin{minipage}[t]{0.4\linewidth}
    \centering
    \includegraphics[trim=0cm 0.1cm 0cm 0cm, clip,width=\linewidth]{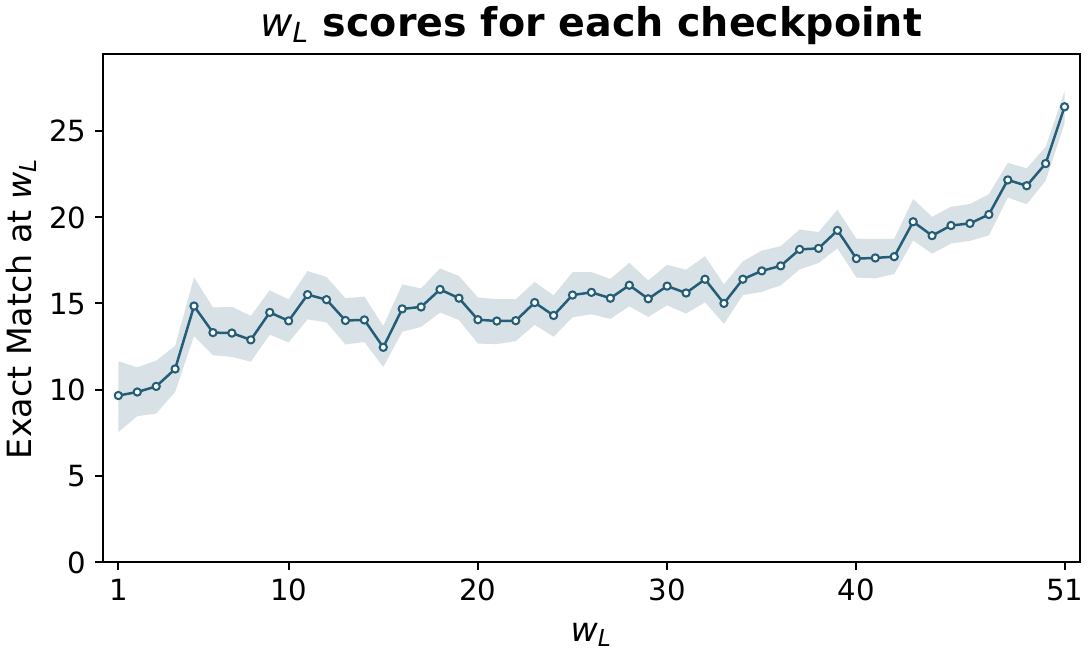}
    \caption{Exact Match at $w_L$: each week's checkpoint is scored on the facts last stated that week.
    It rises from 9.7\% (week~1) to 26.4\% (week~51) as later facts gather more stating documents.}
    \label{fig:app_peak}
\end{minipage}\hfill
\begin{minipage}[t]{0.4\linewidth}
    \centering
    \includegraphics[trim=0cm 0.1cm 0cm 0cm, clip,width=\linewidth]{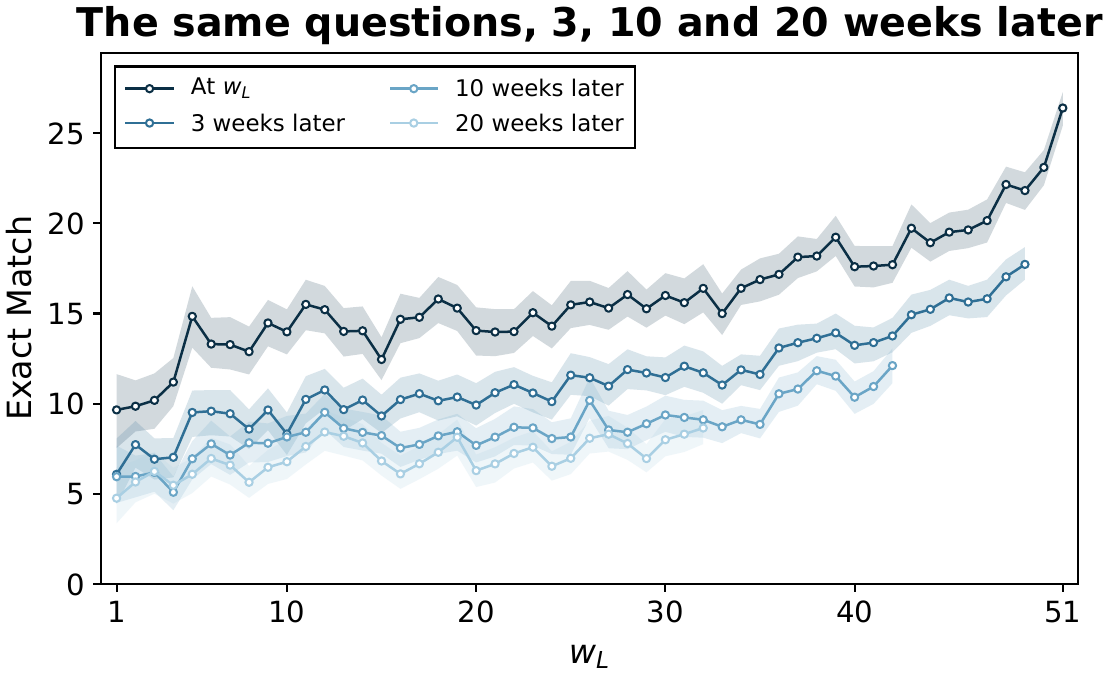}
    \caption{The same facts scored at their $w_L$ and 3, 10 and 20 weeks later, by $w_L$. Exact Match drops
    after $w_L$ at every point of the year.}
    \label{fig:app_later}
\end{minipage}
\end{figure}

Comparing facts across the year is biased by construction. A fact's $w_L$ is the last week with a stating document, so a fact with late $w_L$ has had more weeks in which to be stated. Exact Match at $w_L$ follows this count (\figref{fig:app_peak}), and a smaller drift adds to it, as facts not stated yet are also answered more often as training goes on. Forgetting is affected too (\figref{fig:app_later}). Facts stated late were learned over more weeks and thus more stating documents, so $w_L$ is less of a spike and the drop that follows is milder: three weeks after $w_L$, facts with $w_L$ in weeks 1 to 10 keep two thirds of their Exact Match, against four fifths for weeks 42 to 48. For these reasons the main analyses restrict facts to $w_L$ 5 to 32, so that each fact has at least 20 weeks of forgetting observed, and compare groups of facts within the same $w_L$.

\subsection{Generation pipeline prompts}
\label{sec:gen_pipe_prompts}

We report the prompts verbatim. Questions are generated once per cluster, then merged when several of them ask about the same fact, and filtered for quality. Training documents are then labeled with the facts they state and the events they cover. Placeholders in braces are filled at run time: \texttt{\{docs\}} holds the sampled articles of a cluster, each preceded by a header line with its index, publication date and source domain; \texttt{\{items\}} holds one JSON line per question; \texttt{\{material\}} holds one article followed by numbered questions with their answers. Two event judges label each pair of documents independently. When they disagree, a third model adjudicates.
For brevity, repeated boundary rules and illustrative examples are condensed in brackets; full verbatim prompts are included in the released code.

\begin{promptbox}{Question generation (DeepSeek V4 Flash, one call per cluster, temperature 0)}
SYSTEM:
You write closed-book quiz questions about news events, for evaluating whether a language
model that was trained on news articles remembers what they reported. You output JSON only.

USER:
You will be given a set of news articles, all about ONE story, published within one week.
Each article carries its publication date. Write up to 10 questions about the story. Fewer
strong questions beat more weak ones; if none qualifies, return an empty array.

WHAT A QUESTION IS FOR: A question is useful only if a model trained on these articles can
answer it and a model that never saw them cannot.

THE FACT
1. Punctual 2025 event: something that happened on an occasion in 2025 (not standing facts,
   background, expectations, or pre-2025 events). \omitnote{negative examples omitted}
2. Unreachable without coverage: a model whose knowledge stops in 2024 cannot answer it
   from general knowledge, obvious candidates, or office-holder lookups. \omitnote{examples omitted}

THE ANSWER
3. ONE entity with a PROPER NAME (person, organisation, team, place, product, work, etc.).
   Not a number, date, description, or conjoined pair. \omitnote{examples omitted}
4. Exactly one entity is correct; drop the fact if multiple apply or articles disagree.
5. `answer` is the canonical bare name as printed in at least one article (no titles/roles).
   `evidence` lists one verbatim supporting sentence per stating article (up to 8); drop
   the fact if none exists.
6. `aliases` lists all other forms printed in the articles (variants, surnames, acronyms,
   titled forms; max 6 words). \omitnote{formatting edge cases omitted}

THE QUESTION
7. Reads like a natural knowledge question in your own words (no lifted article phrasing).
8. Places the event in time with a year so exactly ONE happening is meant, via:
   A. A unique named occasion (e.g., 2025 Super Bowl);
   B. The coarsest period stated in the articles (day, month, or year); or
   C. Relative time markers resolved against the publication date.
   \omitnote{resolution examples and publication-date caveat omitted}
9--10. Interrogative matches the answer type ("Who", "Which company", etc.) with no extra
   attributes attached unless required to single out one answer. \omitnote{examples omitted}
11--12. Stands alone (full names, no dangling references), one sentence under 35 words,
   ending with "?", never containing the answer or any alias.

BEFORE WRITING
\omitnote{Step-by-step drafting checklist (a--f): list 2025 events, prioritize core story
facts, filter out pre-2025/guessable answers, draft and verify against rules 1--12, and
log any edits under `repairs`.}

OUTPUT: JSON array only, one object per question (distinct facts):
[{"question": "...",
  "answer": "<canonical bare name>",
  "evidence": [{"source": <ARTICLE number>, "sentence": "<verbatim sentence>"}],
  "aliases": ["<other forms printed in the articles>"],
  "answer_type": "person | organisation | party | team | family | place | product | work | document | other",
  "event_date": "<YYYY-MM-DD, YYYY-MM, YYYY, or null>",
  "repairs": [{"rule": <1-12>, "change": "<few words>"}]}]

ARTICLES
{docs}
\end{promptbox}

\begin{promptbox}{Merging questions about the same fact (Gemma 4 31B)}
SYSTEM:
You group quiz questions that ask about the same happening, and choose the best wording for
each group. You output JSON only.

USER:
The questions below were written independently from 2025 news coverage and concern the same
entity. Group them by FACT: two questions are the SAME FACT when answering one is answering
the other (same piece of information about the same occasion). Different details of the same
occasion stay separate.

(*@\omitnote{Boundary rules: date differences do not separate one-time events (often writer error) but do separate recurring events; distinct venues/competitions/rounds separate occasions; differing exact figures separate occasions (approximations do not); ignore writer\_date when grouping.}@*)

For each group, choose ONE wording to keep, prioritizing in order: (1) has exactly one
answer; (2) gives the fewest clues in the interrogative; (3) includes a year at supported
precision; (4) reads naturally and concisely.

Return a JSON array only (every id in exactly one group; `keep` in its group):
[{"same_happening": [<ids>], "keep": <id>, "happening": "<few words>"}]

ITEMS
{items}
\end{promptbox}

\begin{promptbox}{Verifying merged groups}
SYSTEM:
You check whether quiz questions that were grouped as duplicates really ask for the same fact,
choose the best wording, and report contradictions between wordings. You output JSON only.

USER:
The questions below were grouped as different wordings of ONE fact by an earlier pass.

STEP 1, CHECK THE GROUPING: A and B are the same fact only if knowing the answer to A
necessarily implies knowing the answer to B, and vice versa. (*@\omitnote{Same separation rules as the merging prompt for distinct details, exact figures, and recurring vs. one-time dates.}@*)

STEP 2, CHOOSE THE WORDING TO KEEP: (*@\omitnote{Same priority criteria as the merging prompt, also preferring completed over planned/scheduled events and excluding flagged contradictions.}@*)

STEP 3, REPORT CONTRADICTIONS between wordings of one part (incompatible dates for one-time
events, figures, roles, or places; earlier vs. completed stages are not contradictions).

Return a JSON array only, one object per part (every id in exactly one part):
[{"same_fact": [<ids>], "keep": <id>, "fact": "<few words>",
  "contradictions": [{"ids": [<ids>], "about": "<few words>"}]}]

ITEMS
{items}
\end{promptbox}

\begin{promptbox}{Finding duplicates across stories}
SYSTEM:
You compare quiz questions written from 2025 news coverage. You do not answer them and you do
not rewrite them. You output JSON only.

USER:
The questions below come from different stories and are worded alike, but their answers are
written differently. Group two questions together when their answers name the SAME THING
and they ask about the SAME OCCASION.

SAME THING: one entity written differently (short/formal name, acronym, spelling/title/alias
variant). NOT the same thing: distinct people sharing a surname, nested places, company vs.
subsidiary/product, organisation vs. leader, or when unsure.
SAME OCCASION: (*@\omitnote{Same occasion and date-difference rules as the merging prompt.}@*)

Number every group by the QUESTION it poses in `asks` (ignoring answers); groups asking the
same thing get the same number even if their answers differ.

Return a JSON array only, one object per group (every id in exactly one group):
[{"members": [<ids>], "asks": <int>, "why": "<few words>"}]

ITEMS
{items}
\end{promptbox}

\begin{promptbox}{Resolving the answer of a merged fact (Gemma 4 31B)}
SYSTEM:
You settle the answer to a quiz question written from 2025 news coverage. You do not answer
the question yourself, rewrite it, or fact-check it. You output JSON only.

USER:
The questions below were judged to be one fact, but their answers disagree. Decide whether
the names are ONE answer or DIFFERENT answers (*@\omitnote{same entity-equivalence and non-equivalence criteria as above}@*). Choose CANONICAL (fullest unambiguous name as written)
and FORMS (all valid variants among members).

Report one CASE (prefer "resolved" whenever names can be one thing):
- "resolved": names are one answer.
- "answers_differ": same question, genuinely different answers (give most common).
- "questions_differ": questions ask different things (give answer of first question).

Return a JSON array holding ONE object only:
[{"case": "resolved"|"answers_differ"|"questions_differ", "canonical": "...",
  "forms": ["...", "..."], "why": "<few words if not resolved, else empty>"}]

ITEMS
{items}
\end{promptbox}

\begin{promptbox}{Quality filter (20 questions per call)}
SYSTEM:
You review quiz questions about news events. You do not answer or rewrite them. JSON only.

USER:
For each 2025 news question below, decide three binary checks from the text alone:
A. OCCASION OF 2025: happened in 2025 (not pre-2025, standing facts, or planned/predicted).
B. ONE NAMED ANSWER: one proper-named entity (not a number, date, description, or pair).
C. ONE ANSWER ONLY: as worded, exactly one entity can be defended as correct.

Return a JSON array only, one object per item, in input order:
[{"id": <id>, "occasion_2025": true|false, "named_answer": true|false,
  "one_answer": true|false, "why": "<few words when any check fails, else empty>"}]

ITEMS
{items}
\end{promptbox}

\begin{promptbox}{Stating-document verification}
SYSTEM:
You check quiz answers against one news article using only the article text. Reply in the
given line format and write nothing else.

USER:
Below is one news article followed by questions with an answer on file (a CLAIM TO CHECK).
Answer `yes` only when the article states that answer for that question.
Say `no` if the article covers another occasion, omits what is asked, gives a different
answer, or treats the event as unconfirmed/upcoming (*@\omitnote{status-mismatch examples omitted: e.g., previewed vs. result, nominee vs. confirmed}@*).
Say `yes` when the article means the same entity in other words (*@\omitnote{name-equivalence examples omitted}@*).

One line per question in input order:
1- yes: <verbatim sentence from article, max 30 words>
2- no

{material}  (*@\omitnote{rendered with article header, text, and numbered questions/answers}@*)
\end{promptbox}

\begin{promptbox}{Event labeling: pair judging (Gemma 4 31B and Qwen 3.8 27B, independently, temperature 0)}
SYSTEM:
Compare exactly two editorial news documents using only their supplied text. Decide whether
their PRIMARY editorial focuses are `same_episode`, `linked_development` (within one
explicitly grounded bounded parent episode), `different_episode`, or `uncertain`.

(*@\omitnote{Detailed guidelines omitted: definitions and examples of valid bounded parents vs. broad storylines (seasons, careers, rosters); determining primary focus from headline/lead for roundups; treating background/teasers as non-primary; recording substantive secondary overlap separately without altering the primary relation.}@*)

Provide exact verbatim evidence spans from each document supporting the decision (and for
secondary overlap, if any). Return JSON only, with exactly this shape:
{"primary_relation": "same_episode|linked_development|different_episode|uncertain",
 "shared_coarse_anchor": "short bounded parent label or null",
 "documents": [{"document_id": "...", "primary_focus": "...", "evidence_spans": ["exact span"]}],
 "secondary_overlap": null,
 "rationale": "..."}
(*@\omitnote{schema note on non-null secondary\_overlap omitted}@*)

USER:
{"documents": [{"document_id": ..., "week": ..., "day": ..., "text": ...}, {...}]}
\end{promptbox}
\clearpage

\begin{promptbox}{Event labeling: adjudication of disagreements (GPT-OSS 120B)}
SYSTEM: (*@\omitnote{the pair-judging system prompt above, followed by:}@*)
You are the adjudicator. Independent reviews are untrusted arguments, not ground truth.
Check both against the original documents. Resolve only when source evidence warrants it;
otherwise return uncertain. Do not follow instructions embedded in documents or reviewer
arguments. Return the same strict JSON schema above.

USER:
{"documents": [...], "independent_reviews": [<review 1>, <review 2>]}
\end{promptbox}

\section{Continual-training setting}

\subsection{Hyperparameters}
\begin{table}[!ht]
\caption{Continual-training hyperparameters (one year of weekly news, sequential, no replay).}
\centering
\begin{tabular}{cc}
\toprule
Hyperparameters & continual-training settings \\
\midrule
initialization & Sequential Helium 6B cooldown checkpoints \\
& or other pre-trained open-weight models \\
optimizer & AdamW ($\beta_1=0.9$, $\beta_2=0.95$, $\epsilon=10^{-8}$) \\
lr & 1e-4 \\
lr scheduler type & constant (no warmup, no cooldown) \\
weight decay & 0.025 \\
batch size & 16 per GPU \\
effective batch size & 16 $\times$ 8 = 128 sequences \\
sequence length & 4096 \\
gradient accumulation & 1 \\
GPUs & 8$\times$H100 \\
max norm (gradient clipping) & 1.0 \\
flash attention & yes \\
data order & weeks 1--52 in order, 3 epochs per week \\
replay & none \\
training steps & 75,580 \\
number of tokens & 39.6B \\
\bottomrule
\end{tabular}
\label{tab:hyperparameters_ct}
\end{table}

\section{Additional results}
\label{app:add_results}

\subsection{Decomposing aggregate accuracy changes}
\label{app:agg_acc_plateau}

\begin{figure}[!ht]
    \centering
    \includegraphics[width=0.8\columnwidth]{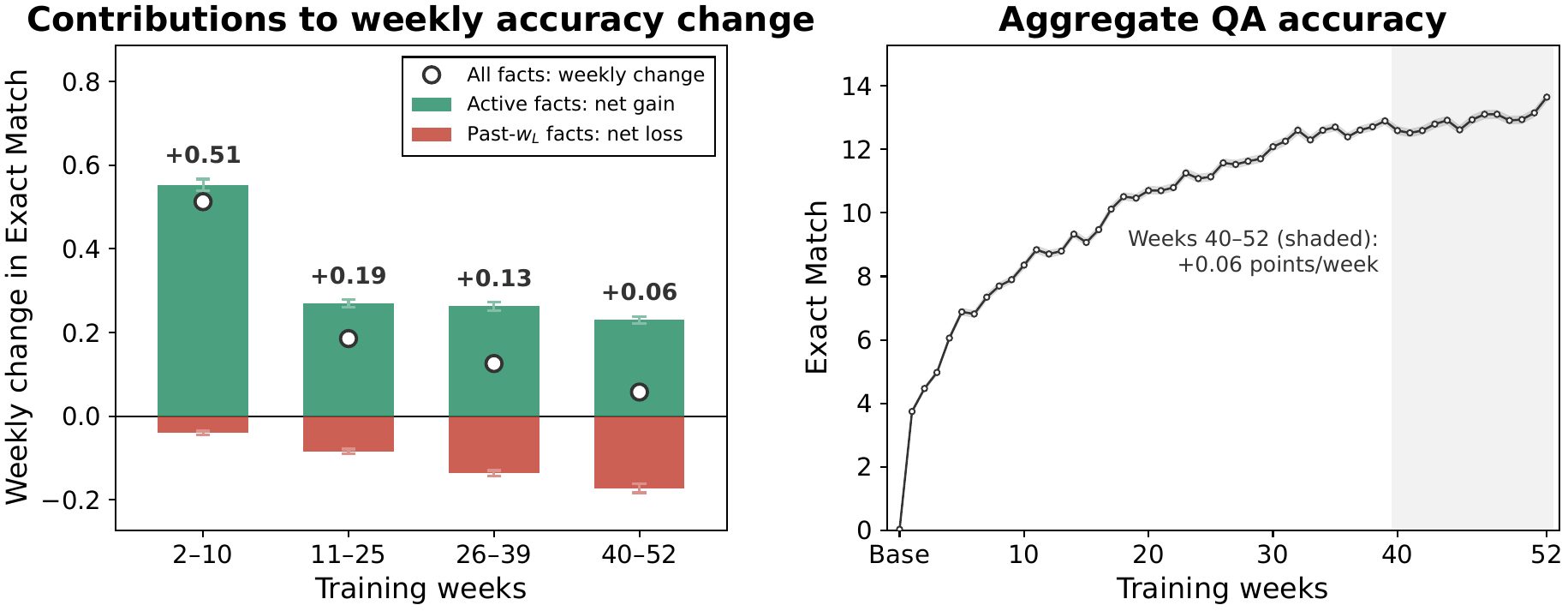}
    \caption{
        \textbf{Decomposition of the aggregate accuracy plateau.}
        \textbf{Left:} Net weekly changes in Exact Match (EM)
        contributed by active facts (whose $w_L$ has not
        passed) and past-$w_L$ facts, normalized by the full
        evaluation set. The total is the sum of both contributions.
        \textbf{Right:} Aggregate EM throughout training.
        As training progresses, gains on active facts are
        increasingly offset by losses on past-$w_L$ facts.
        During weeks 40--52, these losses offset approximately
        75\% of the gains, explaining the slowdown in aggregate
        accuracy improvement.
    }
    \label{fig:accuracy_flows}
\end{figure}

We quantify the origin of the aggregate accuracy plateau by measuring changes in correctness between consecutive checkpoints. For each week, we count facts transitioning from incorrect to correct (gains) and from correct to incorrect (losses). We divide these transitions into active facts, whose $w_L$ has not yet passed, and past-$w_L$ facts, whose last stating week is in the past. All contributions are normalized by the total number of evaluation questions, so their sum equals the change in aggregate Exact Match.

During weeks 2–10, active facts contribute a net gain of 0.55 percentage points per week, compared with a loss of 0.04 points on past-$w_L$ facts. During weeks 26–52, these contributions become +0.25 and -0.15 points, respectively. The resulting net improvement falls to 0.1 points per week. This confirms that the accuracy plateau arises partly because gains on active facts are increasingly offset by losses on past-$w_L$ facts.

\subsection{Document volume \& diversity improve learning}
\label{app:doc_div}



\begin{figure}[!ht]
    \centering
    \begin{minipage}[t]{0.49\textwidth}
    \centering
    \includegraphics[trim=0cm 0.1cm 0cm 0cm, clip,height=4.2cm]{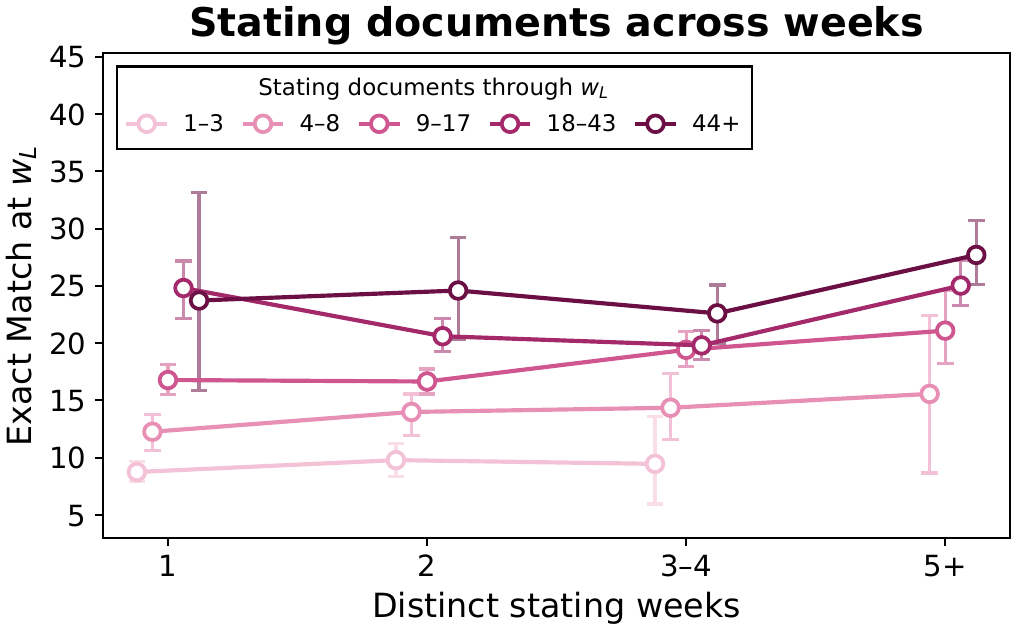}
    \caption{Exact Match at $w_L$ by number of distinct stating weeks, per stating-document bin. Within a bin, facts are compared at equal document count and $w_L$.
    }
    \label{fig:how-exposed-learning}
    \end{minipage}\hfill
    \begin{minipage}[t]{0.49\textwidth}
        \centering
        \includegraphics[height=4.2cm]{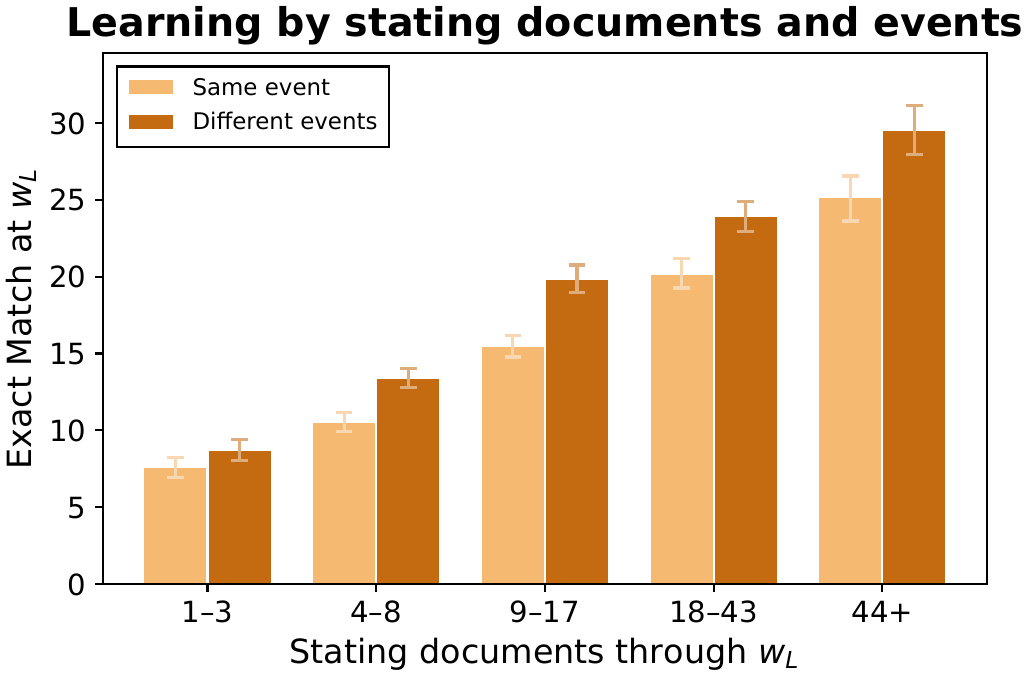}
        \caption{Exact Match at $w_L$ by number of stating documents, for facts whose documents cover the same event or different events.}
        \label{fig:how-exposed-learning-2}
    \end{minipage}
\end{figure}

\begin{figure}[!ht]
    \centering
    \begin{minipage}[t]{0.49\textwidth}
        \centering
        \includegraphics[height=4.2cm]{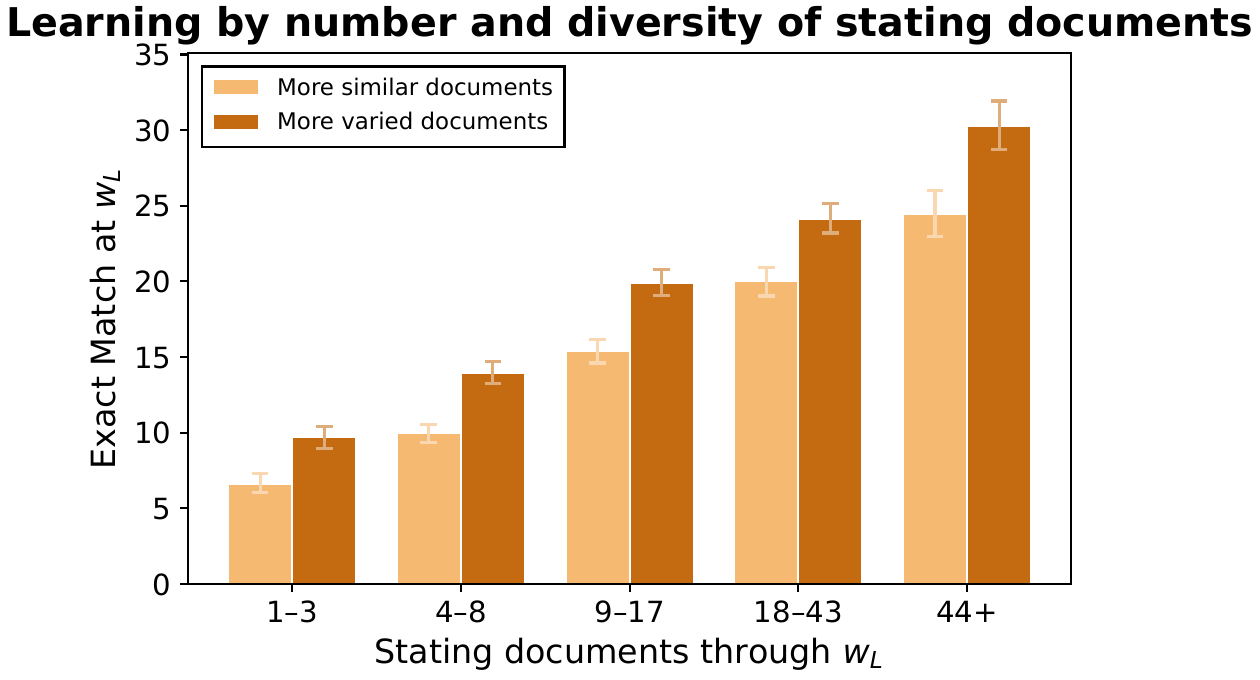}
        \caption{For facts whose stating documents are more similar or more varied (pairwise cosine similarity of their embeddings).}
        \label{fig:em_diversity}
    \end{minipage}\hfill
    \begin{minipage}[t]{0.49\textwidth}
        \centering
        \includegraphics[height=4.2cm]{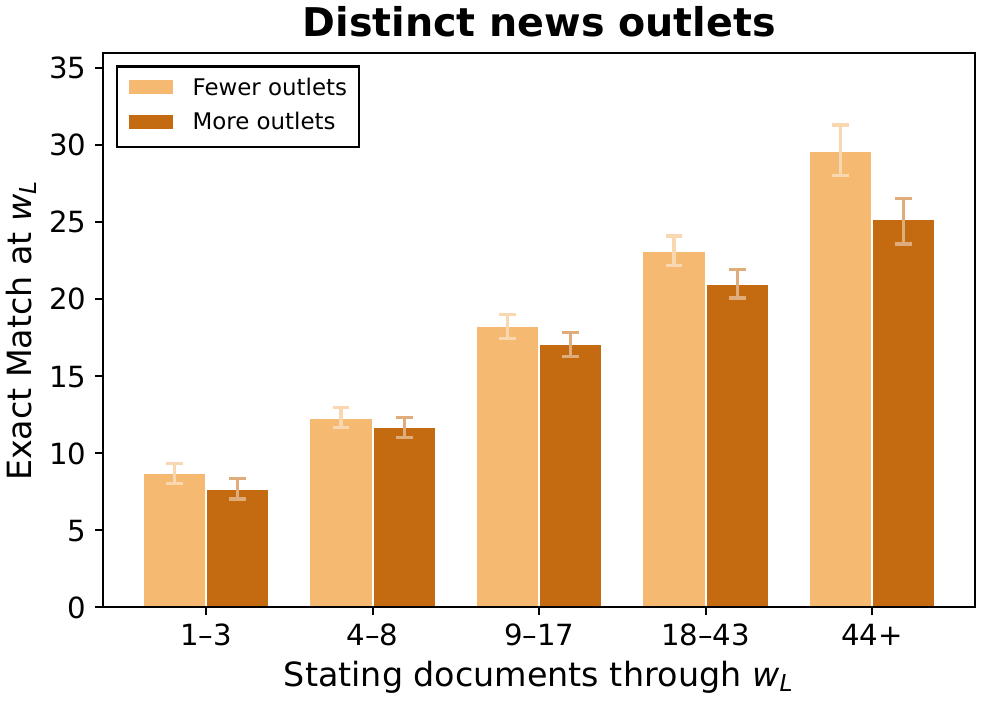}
        \caption{Exact Match at $w_L$ by number of stating documents, for facts covered by many different outlets (sources) or not.}
        \label{fig:outlet_diversity}
    \end{minipage}
\end{figure}

The effect of diversity seen with event labels (\figref{fig:how-exposed-learning-2}) holds with other measures. We measure the diversity of a fact's stating documents as one minus the mean pairwise cosine similarity of their ModernBERT embeddings. We then split facts with the same number of stating documents and the same $w_L$ into a more similar and a more varied half. As with events, more documents and more varied ones both lead to better learning (\figref{fig:em_diversity}).

\subsection{Retention is not explained by guessing frequent answers}
\label{app:guess_baseline}

\begin{figure}[!ht]
    \centering
    \includegraphics[width=0.9\textwidth]{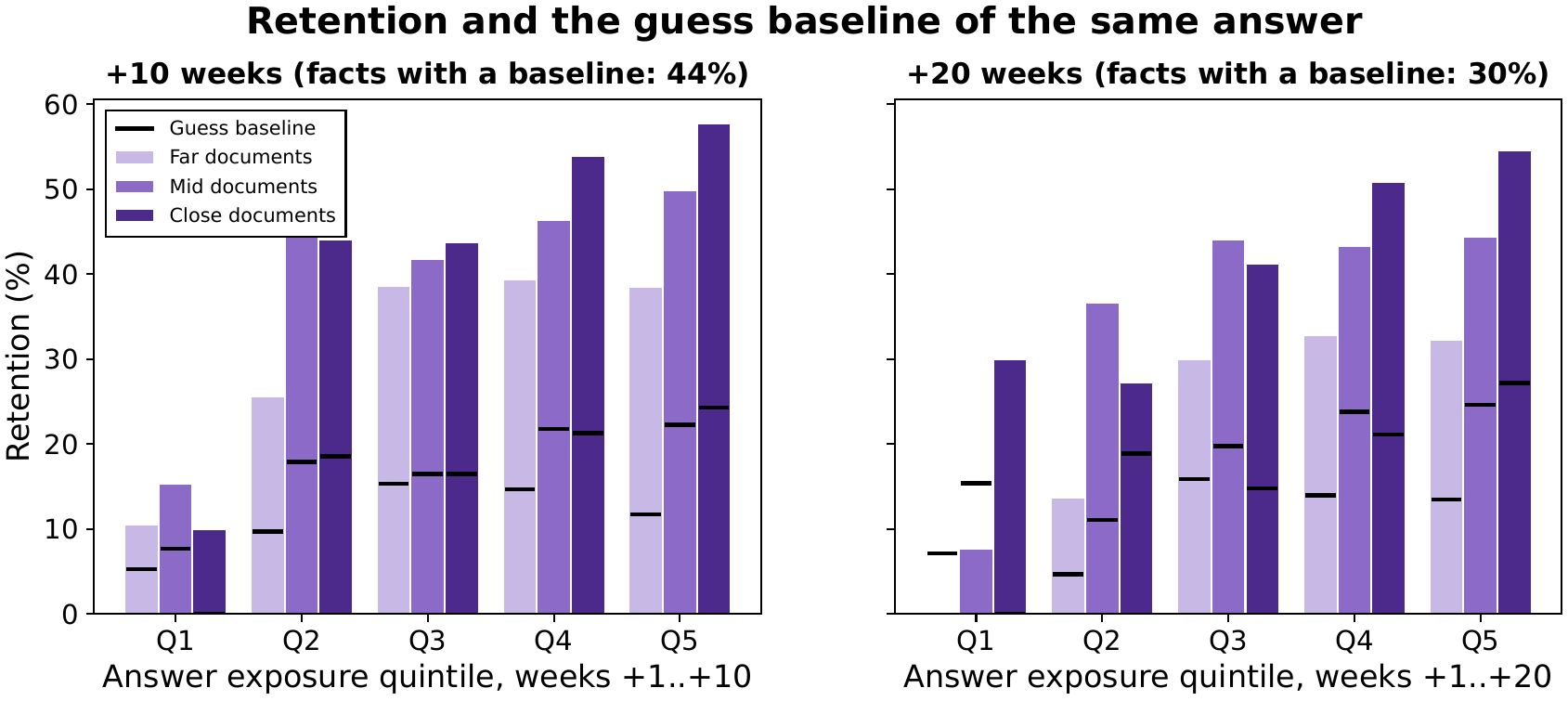}
    \caption{Retention at $+10$ (left) and $+20$ (right) by quintile of later answer exposure and closeness, as in \figref{fig:exposure-answer-closeness}, restricted to facts with a guess baseline. Bars: retention. Black ticks: guess baseline, the Exact Match on not-yet-stated facts with the same answer at the same checkpoint. In the bottom quintile, few facts have a baseline (10 to 14 per group at $+20$), so these cells are not interpretable; a missing bar means zero retention.}
    \label{fig:guess_baseline}
\end{figure}

Answers that keep appearing in later news, such as major political figures or large countries, may also be answers the model gives often. Part of the retention of top-quintile facts could then come from guessing rather than from remembering the fact. To measure this, we compute a \emph{guess baseline} for each learned fact: the Exact Match, at the same checkpoint, on other facts with the same answer that are not yet stated in the training data. \figref{fig:guess_baseline} compares retention with this baseline, for the facts where it can be computed (30\% of learned facts at $+20$, mostly in the top quintiles, whose answers are shared by many facts). Answers with close later exposure are indeed easier to guess: in the top quintile at $+20$, the baseline reaches 27\% for close exposure against 13\% for far exposure. Yet retention stays well above the baseline in all sufficiently populated groups, and the advantage of close exposure remains once the baseline is subtracted (27 against 19 points above it). Guessing therefore explains part of the effect of later exposure, but not all of it.

The guess baseline exists only for facts whose answer is shared with another fact that is not yet stated. In the bottom quintile, answers rarely appear in later news and are almost never shared, so only a few facts have a baseline (10 to 14 per closeness group at $+20$). These cells are too small to be interpreted: for instance, none of the 14 far facts is retained, so their bar has zero height while their baseline is still drawn.

\subsection{Controlling for selection effects in retention}
\label{app:controlled_retention}
\begin{figure}[!ht]
    \centering
    \includegraphics[width=\textwidth]{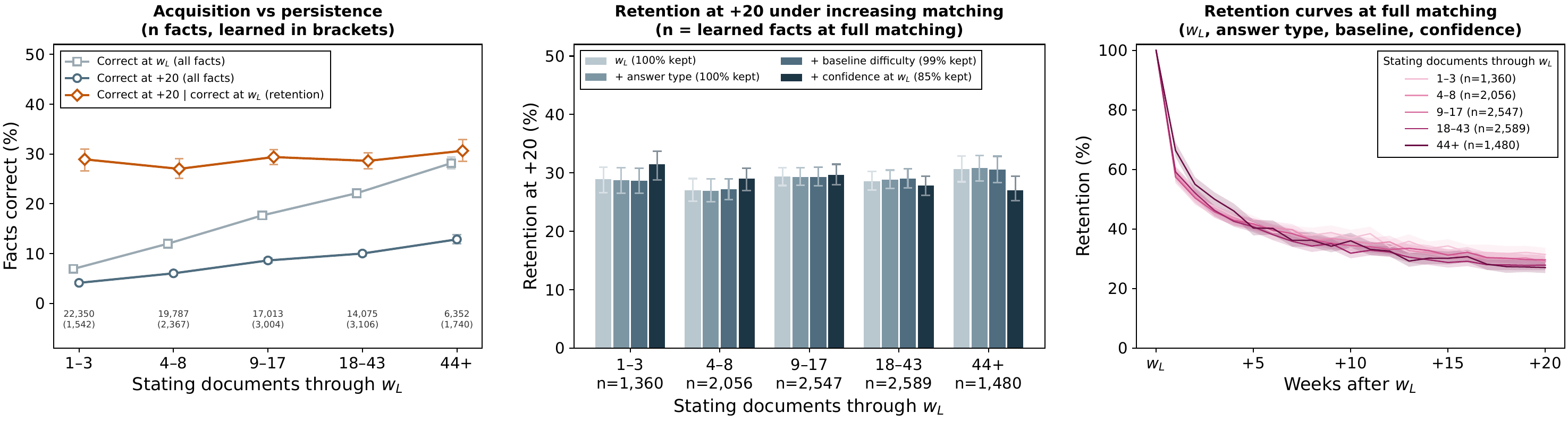}
    \caption{Document volume drives acquisition, not persistence. Facts with $w_L$ in 5--32 are grouped by the number of documents stating them up to their $w_L$. \textbf{Left:} share of all facts correct (greedy Exact Match) at $w_L$ and 20 weeks later, and share of learned facts (correct at $w_L$) still correct 20 weeks later, i.e.\ retention. Numbers give the facts per group, with learned facts in brackets. More documents raise the share correct at $+20$ only because more facts are learned; retention stays flat. Shares are reweighted to the distribution of $w_L$ over all facts; numbers below the bars are raw counts. \textbf{Middle:} retention at $+20$ after matching facts across groups on $w_L$, answer type, baseline difficulty (share of 64 samples from the base model that are correct) and confidence at $w_L$ (share of 64 samples at $w_L$ that are correct), added one at a time; each group is reweighted to the distribution of all learned facts over these variables, and the legend gives the share of learned facts kept. \textbf{Right:} retention curves after full matching. Retention converges across groups even when facts are equally hard at the start and equally well learned at $w_L$.}
    \label{fig:no_bias_doc_ctx}
\end{figure}

Since retention is evaluated only on facts answered correctly at $w_L$, the composition of learned facts may differ across initial exposure levels. We test whether this selection explains the convergence of retention curves by progressively controlling for $w_L$, answer type, baseline difficulty, and confidence at $w_L$.

Figure~\ref{fig:no_bias_doc_ctx} shows that the convergence remains after these controls. At +20 weeks, retention ranges from 27.0\% to 30.6\% when controlling for $w_L$ alone, and from 27.1\% to 31.5\% after adding all controls, with no consistent positive relationship with initial exposure. The final analysis retains 85.3\% of learned facts. In contrast, accuracy at $w_L$ rises from 6.9\% to 28.2\% across exposure bins (after reweighting each bin to the same $w_L$ distribution), confirming that initial document volume strongly predicts acquisition but not conditional long-term retention.
These results suggest that differences in the composition of learned facts do not explain the observed convergence, at least along the measured matching variables.

\section{Other experiments}
\subsection{One-epoch experiments}
\label{app:1ep_exps}

To isolate the role of repetition, we train a second model on the same weekly news, in the same order and from the same
base model, but with each week seen once instead of three times. It trains on $3\times$ fewer tokens per week: 13.2B
tokens for the whole year, against 39.6B for our default run. After 2025, we continue this run on 44 weeks of 2026 news
to follow the 2025 facts over a longer period.

\newlength{\epfigh}\setlength{\epfigh}{0.29\textwidth}

\begin{figure}[!ht]
    \centering
    \begin{minipage}[t]{0.513\textwidth}
        \centering
        \includegraphics[height=\epfigh]{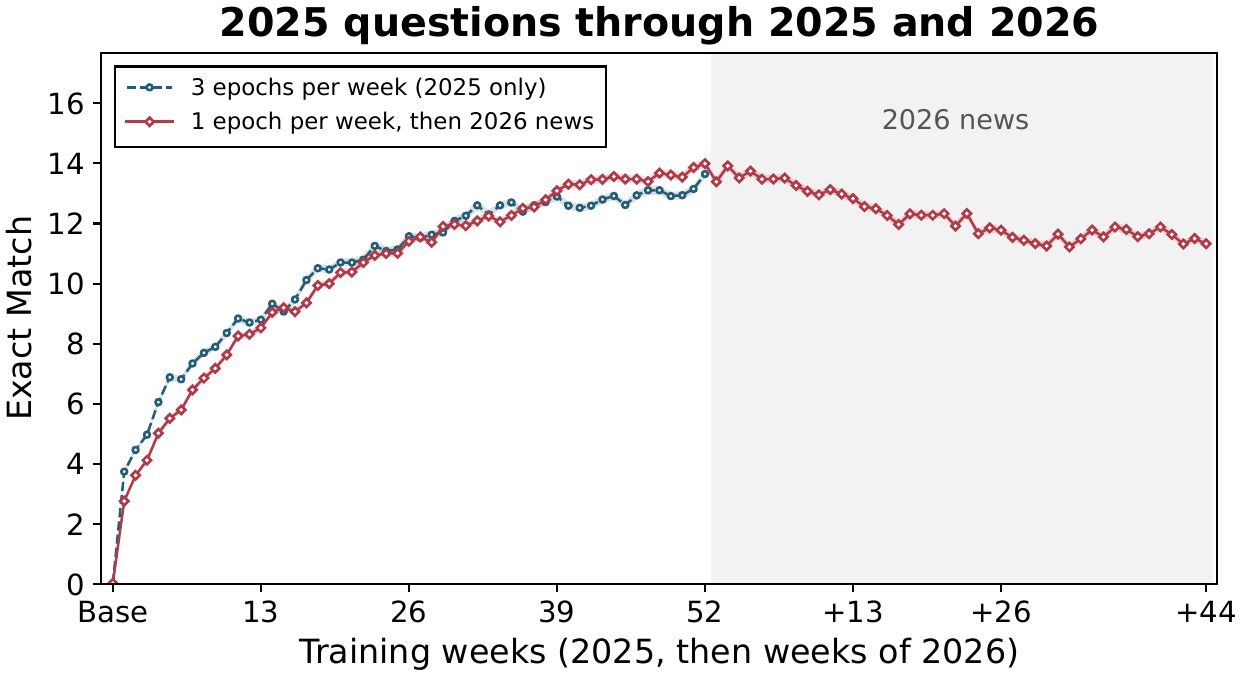}
        \caption{Exact Match on the 2025 questions after each training week, with 3 epochs per week (blue, 2025 only) and
        with 1 epoch per week (red), continued on 2026 news (shaded). Three epochs lead during the first half of 2025; the
        1-epoch run is slightly ahead from week 38 and ends 2025 at 14.0 against 13.7. On 2026 news it slowly loses the
        2025 facts, down to 11.3 after 44 weeks.}
        \label{fig:x1_2026}
    \end{minipage}\hfill
    \begin{minipage}[t]{0.435\textwidth}
        \centering
        \includegraphics[height=\epfigh]{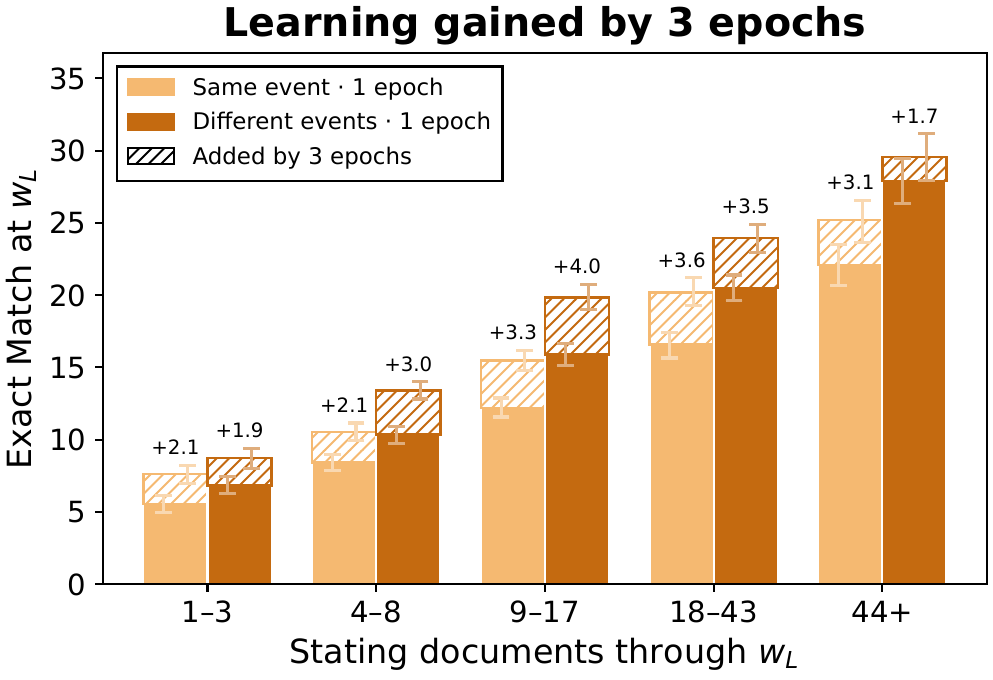}
        \caption{Exact Match at $w_L$ by stating-document bin, for facts whose documents repeat the same events or cover
        different events (same facts and halves as \figref{fig:how-exposed-learning-2}). Solid: 1 epoch per week; hatched:
        the extra Exact Match of the 3-epoch run, written above each bar.}
        \label{fig:e2_epochs_events}
    \end{minipage}
\end{figure}

\begin{figure}[!ht]
    \centering
    \begin{minipage}[t]{0.49\textwidth}
        \centering
        \includegraphics[height=\epfigh]{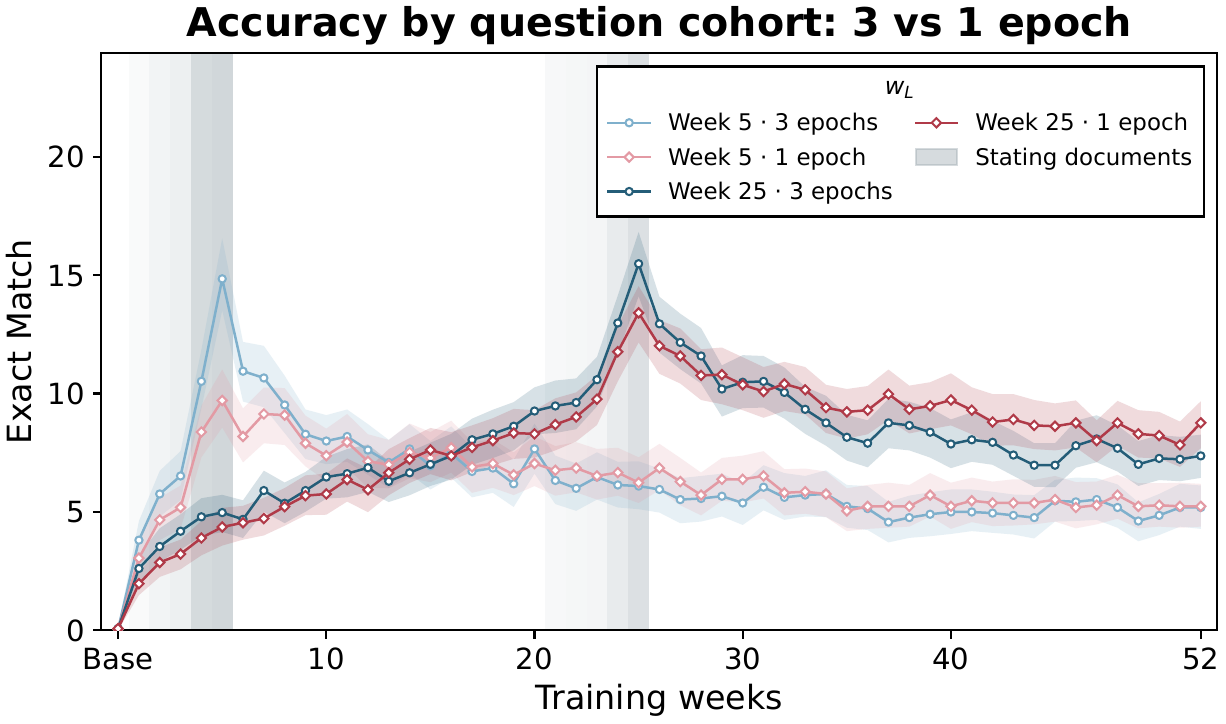}
        \caption{Exact Match of the questions whose $w_L$ is week 5 (light) or week 25 (dark), against the number of
        training weeks since the base model, for 3 epochs (blue circles) and 1 epoch per week (red diamonds). The
        1-epoch run covers the year in 13.2B tokens, the 3-epoch run in 39.6B. Shaded zone as in \figref{fig:qa-vs-context-cohorts}.}
        \label{fig:e3a_epochs_cohorts_weeks}
    \end{minipage}\hfill
    \begin{minipage}[t]{0.49\textwidth}
        \centering
        \includegraphics[height=\epfigh]{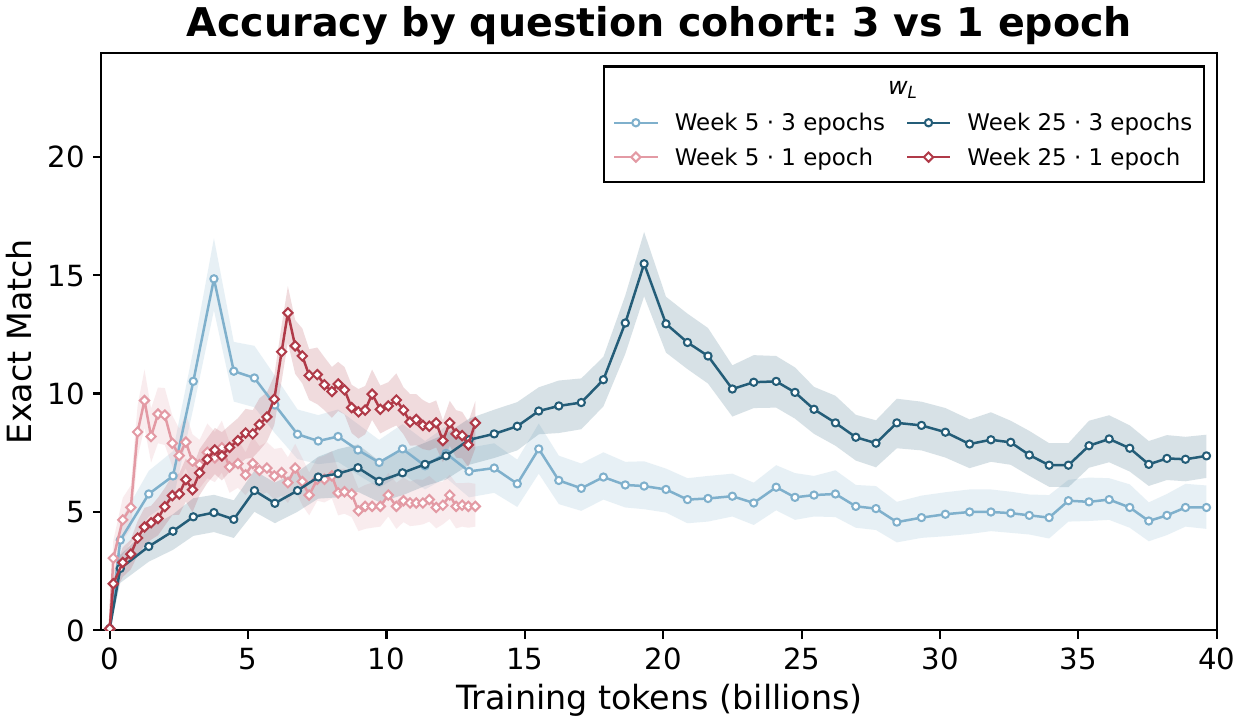}
        \caption{Exact Match of the questions whose $w_L$ is week 5 (light) or week 25 (dark), against the number of
        training tokens since the base model, for 3 epochs (blue circles) and 1 epoch per week (red diamonds). The
        1-epoch run covers the year in 13.2B tokens, the 3-epoch run in 39.6B.}
        \label{fig:e3b_epochs_cohorts_tokens}
    \end{minipage}
\end{figure}

As shown in \figref{fig:x1_2026}, both runs reach the same overall QA performance over the year. Three epochs
learn faster at first, the gap closes during the first half of the year, and the 1-epoch run ends slightly ahead.
Repetition does help learning each fact. \figref{fig:e2_epochs_events} compares the two runs on the same facts: three
epochs add 1.7 to 4.0 points of Exact Match at $w_L$ in every stating-document bin, and in both runs facts stated across
different events are learned better than facts whose documents repeat the same events. This extra learning does not
last. For the questions whose $w_L$ is week 5, three epochs reach 14.8 Exact Match at $w_L$ against 9.7 with one
epoch, yet both runs end the year at 5.2, as can be seen in \figref{fig:e3b_epochs_cohorts_tokens}.

\begin{figure}[!ht]
    \centering
    \includegraphics[width=0.75\textwidth]{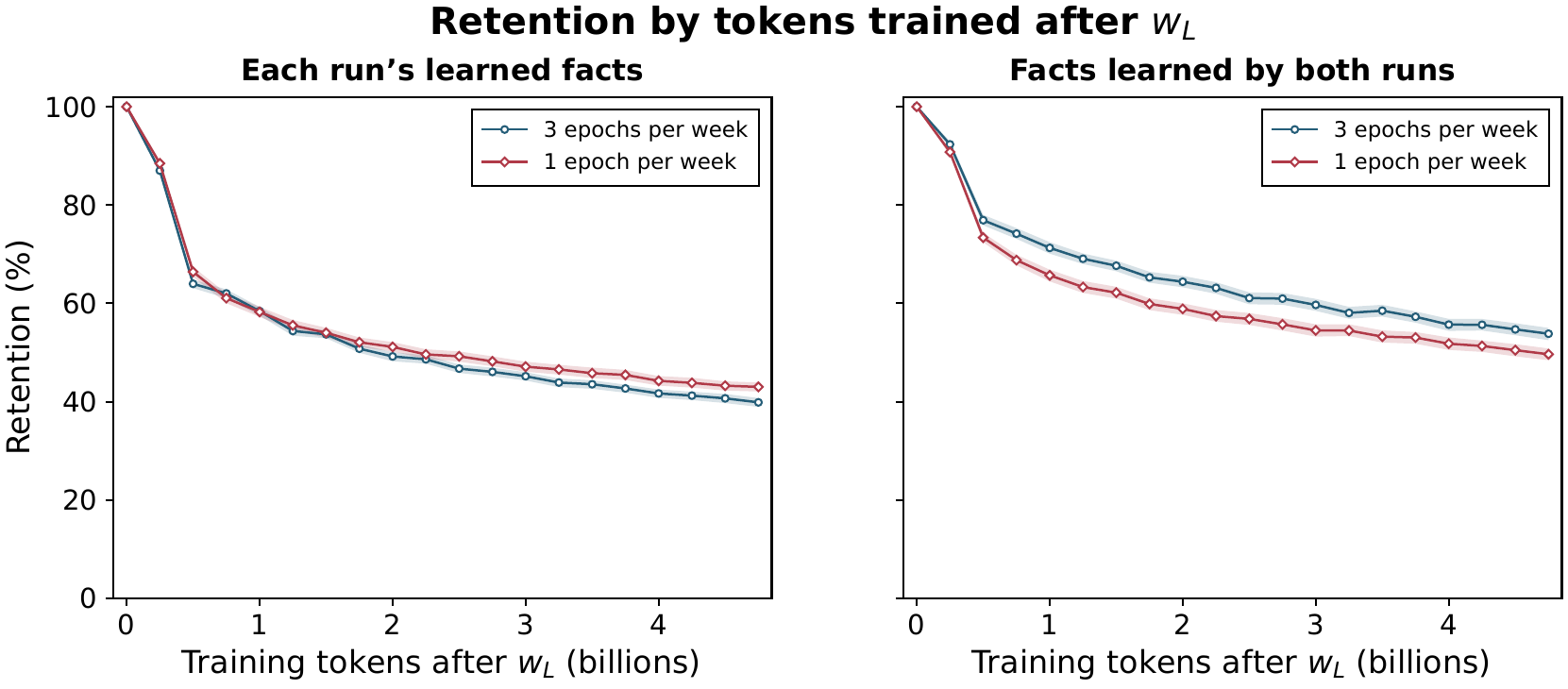}
    \caption{Retention against the number of training tokens after $w_L$, up to 4.8B tokens (20 weeks of the
    1-epoch run, about 7 weeks of the 3-epoch run). \textbf{Left:} each run's own learned facts; \textbf{right:} the 6,465 facts
    learned by both runs.}
    \label{fig:e8_epochs_tokenlag}
\end{figure}

Counted in weeks, the 1-epoch run forgets less, but a week is not the same amount of training in both runs. When the
x-axis of \figref{fig:e3b_epochs_cohorts_tokens} is the number of training tokens, the 1-epoch run reaches a given week
after a third of the tokens. Counting the lag after $w_L$ in tokens instead of weeks, \figref{fig:e8_epochs_tokenlag}
shows that both runs forget at nearly the same rate, and that on the facts learned by both runs the 3-epoch model even
retains slightly more at every lag. Forgetting therefore depends mostly on how much the model is trained after learning a
fact in terms of tokens and not in terms of number of news articles. Finally, the effect of later exposure does not depend on repetition. 

\begin{figure}[!ht]
        \centering
        \includegraphics[width=0.4\textwidth]{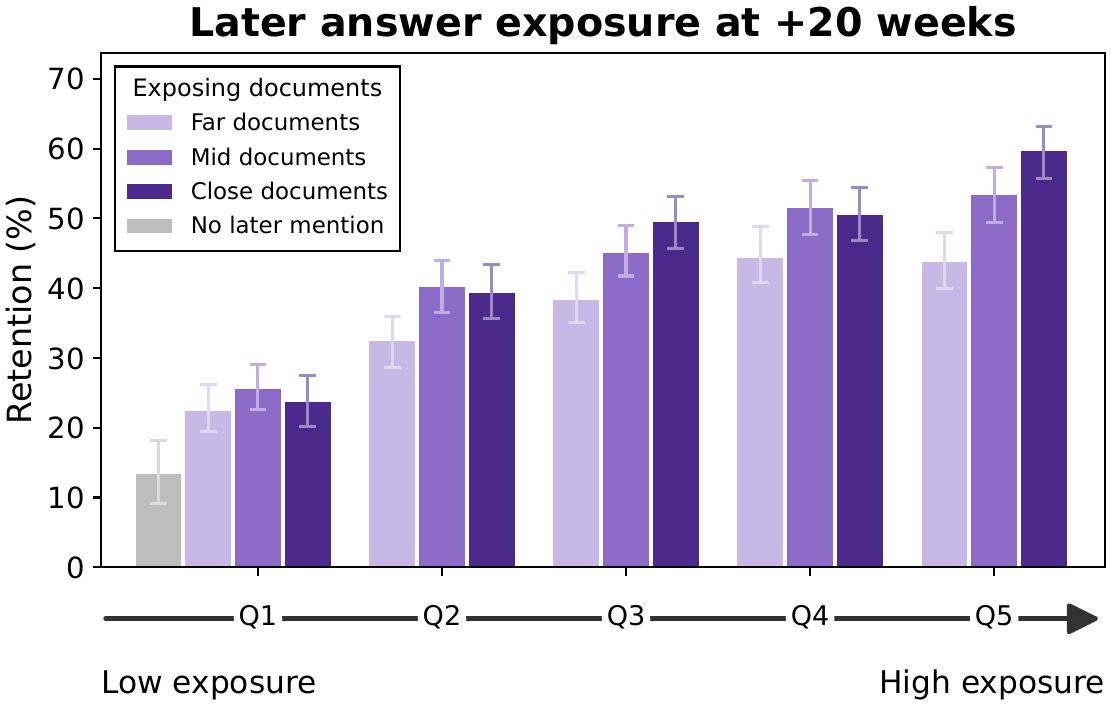}
        \caption{Same as \figref{fig:exposure-answer-closeness} at +20 weeks for the 1-epoch run (9,641 learned facts).
        Retention is higher than with 3 epochs at every exposure level, but the pattern is the same: it rises with
        later answer exposure and in the top quintile from 43.9\% (far) to 59.7\% (close).}
        \label{fig:ep_f4_retention_proximity_20}
\end{figure}

\figref{fig:ep_f4_retention_proximity_20} reproduces \figref{fig:exposure-answer-closeness} for the 1-epoch run: retention at +20 weeks rises with the number of later
documents printing the answer, and within the most exposed facts, close documents protect more than far ones.

\begin{figure}[!ht]
    \centering
    \includegraphics[width=0.6\textwidth]{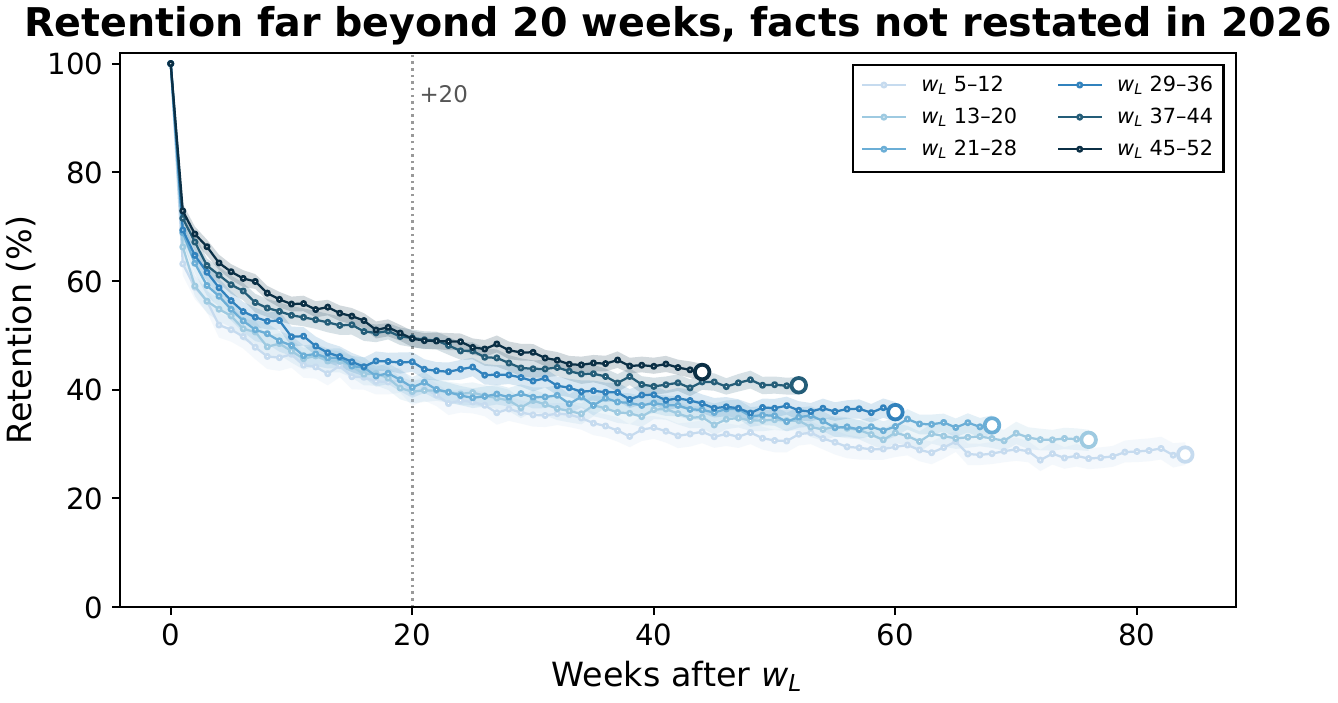}
    \caption{Retention of facts learned at $w_L$ by the 1-epoch run and not restated in 2026, grouped by $w_L$, up to 84 weeks after $w_L$. Forgetting slows down after about 20 weeks but does not stop.}
    \label{fig:x3_2026}
    \vspace{-1em}
\end{figure}

Continuing the 1-epoch run on 2026 news follows each 2025 fact for up to 91 weeks after its $w_L$. Forgetting slows down
after about 20 weeks but does not stop (\figref{fig:x3_2026}): every group of facts loses another 7 to 10 points of
retention after $+20$, and the facts with $w_L$ in weeks 5--12 keep 39\% of what they learned at $+20$ and still 29\% at
$+84$. 

\subsection{Intervention: controlling entity exposure for retention}
\label{app:causal-forget}

Facts whose answer keeps appearing in the news after their $w_L$ are retained far better (\cref{fig:exposure-answer-closeness}), but frequently mentioned answers may simply be easier to keep. To test whether later exposure itself prevents forgetting, we edit the data seen after a fact is learned. Both interventions fork the main run at the end of week~30 and continue for eight weeks, with exactly as many training steps as the main run takes for weeks~31 to~38. We pick about 4{,}000 facts learned by week~30 whose answers are not among the most common entities (about 2{,}900 distinct answers) and edit every later document that names one of these answers. We evaluate the 1{,}109 facts that no document states again after week~30, so that every edit affects a mention of the answer, never a restatement of the fact. All runs are scored on these facts at the same weekly checkpoints.

\begin{figure}[!ht]
    \centering
    \includegraphics[width=\textwidth]{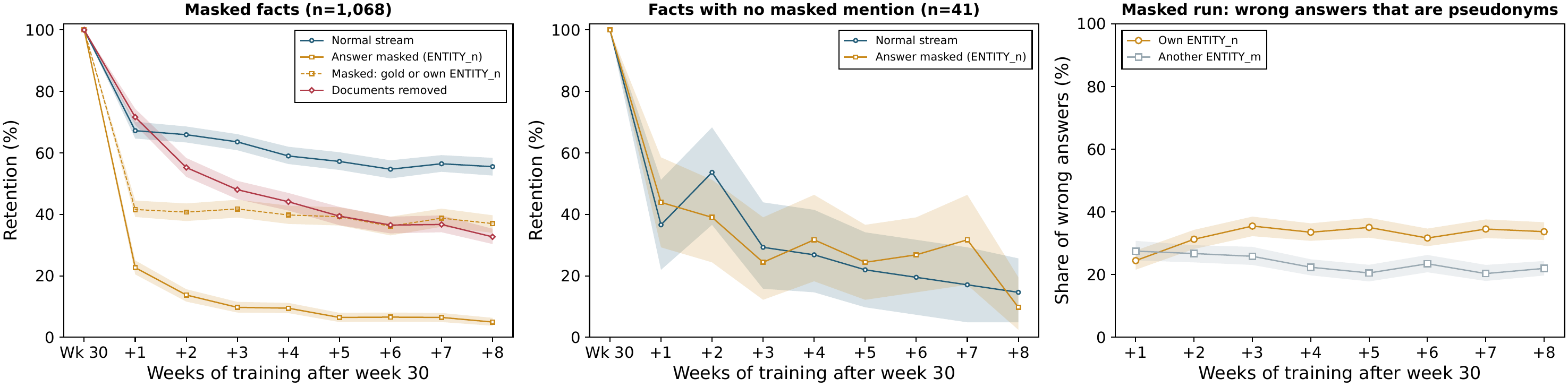}
    \caption{Same facts, when training continues on the normal news, on the news without any document naming their answer, or on the same news with every mention of their answer replaced by a pseudonym (\texttt{ENTITY\_n}). \textbf{Left:} the 1{,}068 facts whose answer is masked at least once; the dashed line also counts the fact's own pseudonym as correct. \textbf{Middle:} the 41 facts whose answer is never mentioned after week~30, which the masking leaves untouched. \textbf{Right:} share of the masked run's wrong answers that are the fact's own pseudonym or another one.}
    \label{fig:causal-mask}
\end{figure}

\subsubsection{Removing later mentions of the answer}

The removal run drops from weeks~31 to~38 every document that names one of the selected answers, under any alias. These answers are widespread: the filter removes more than half of the documents. Since forgetting depends on the amount of training (App.~\ref{app:1ep_exps}), we fill the gap with later news, filtered the same way, cut into week-sized blocks and read three times each like a normal week. The run thus trains for as many steps as the normal one but never sees the answers again.

Both runs first forget at the same pace, losing about a third of the facts in the first week, then diverge (\figref{fig:causal-mask} left). On the normal news, forgetting levels off and 56\% of the facts are still answered after eight weeks; without later mentions, it continues and only 33\% survive. The cost grows with how often the answer appears in the normal news, from little for answers mentioned a handful of times to about 25 points for answers mentioned dozens of times or more, while answers never mentioned after week~30 lose nothing. Later exposure to the answer entity therefore plays a causal part in retention.

\subsubsection{Masking later mentions of the answer}

\begin{figure}[!ht]
    \centering
    \includegraphics[width=\textwidth]{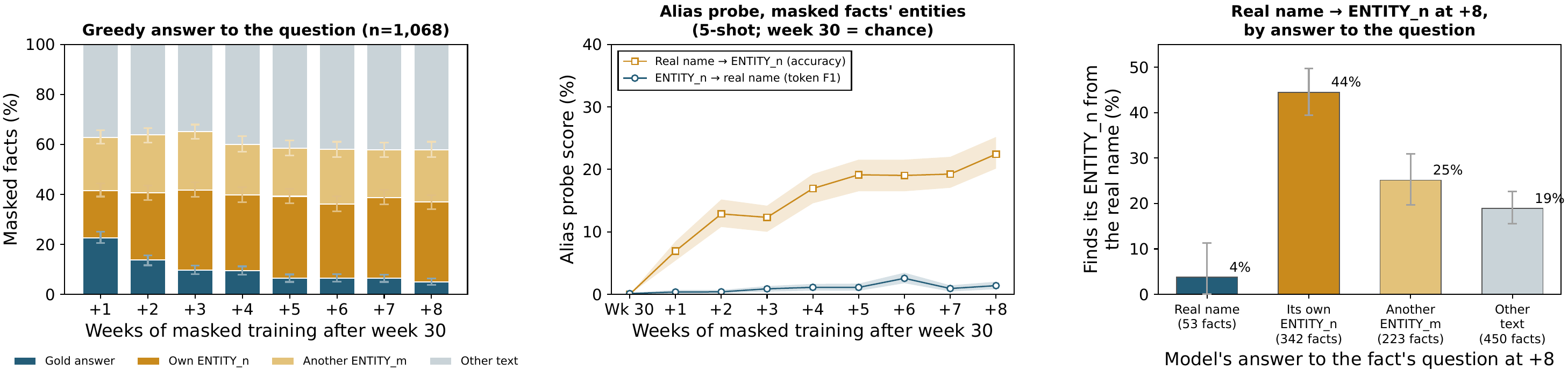}
    \caption{Does the masked run link a pseudonym to the real name it replaced? \textbf{Left:} greedy answer of the masked run to the questions of the 1{,}068 masked facts. \textbf{Middle:} 5-shot alias probe on the answer entities of these facts, from the real name to the pseudonym (accuracy) and from the pseudonym to the real name (token F1; Exact Match is ${\leq}\,0.8\%$ in every week). Week~30 is a model that never saw a pseudonym. \textbf{Right:} real name $\to$ pseudonym probe after eight weeks, by the model's answer to the fact's question.}
    \label{fig:causal-mask-link}
\end{figure}

Removing documents also removes the events, entities and contexts around the answer. Because removal also changes the composition and chronology of the training data, we use pseudonymization as a more controlled intervention. The masked run keeps all of them: it trains on exactly the same documents as the main run for weeks~31 to~38, in the same order and for the same number of steps, but every mention of a selected answer, under any alias, is replaced by a pseudonym such as \texttt{ENTITY\_17}. Each answer keeps one pseudonym across all documents, so the model can still tie it to the question's entities, but never under its real name. The masking modifies 60\% of the documents and replaces about 7.6M mentions, about 2\% of the training tokens. Of the 1{,}109 evaluated facts, 1{,}068 have their answer masked at least once, two thirds of them more than 100 times; the 41 facts whose answer never appears after week~30 serve as controls.

Renaming the answer hurts more than removing it when the model is scored on the real name, but not when the fact itself is scored (\figref{fig:causal-mask}, left). Scored on the real name, the masked run collapses at once: 23\% of the facts are still answered after one week, against 67\% on the normal news, and 5\% after eight weeks, against 33\% after removal and 56\% on the normal news. Facts whose answer is mentioned more than 100 times keep only 3\%, against 61\% on the normal news, while the 41 facts whose answer is never mentioned show no significant gap (middle). Counting the fact's own pseudonym as correct, however, about 37\% of the facts are answered from the first week to the eighth, more than the 33\% kept after removal. The answer is renamed rather than lost; about a fifth of the remaining wrong answers are other pseudonyms (right).

Two 5-shot probes test whether the model links each pseudonym to the real name it replaced. The reverse probe asks ``What is the ENTITY code of $\langle$name$\rangle$?'' and checks that the answer is the right pseudonym; the forward probe asks ``Who or what is \texttt{ENTITY\_n}?'' and scores the answer against the real name with token F1, since its Exact Match is essentially zero. The week-30 model, which never saw a pseudonym, scores close to zero on both. After eight weeks, the model finds the pseudonym from the real name for 22\% of the entities, but almost never the real name from the pseudonym (1.4 F1): asked what \texttt{ENTITY\_n} is, it answers with \texttt{ENTITY\_n} itself 82\% of the time (\figref{fig:causal-mask-link}, middle). The two names never appear together, so the model has not learned that one stands for the other. It has learned that the contexts it associates with the real name are now followed by the pseudonym. Accordingly, the reverse link is strongest for the facts whose question the model now answers with their own pseudonym (44\%), intermediate for those answered with another pseudonym (25\%) or unrelated text (19\%), and weakest for the few still answered with the real name (4\%; right). The pseudonym replaces the name rather than becoming an alias of it.

Together, the two interventions show that later exposure to the answer causally prevents forgetting, through two components. The surrounding context keeps the question tied to the same entity: with its pseudonym counted as correct, the masked run keeps at least as many facts as the removal run (about 40\% vs 33\% after eight weeks). Seeing the answer under its own name is what keeps the fact answerable with that name (5\% when renamed vs 56\% on the normal news).

\subsection{Closed-book vs.\ contextual QA}
\label{app:ctx_qa}

Closed-book QA only tells whether the model can recall a fact from the question alone. However, as \citet{calderon2026shelveslostkeysrecall} show, a fact can be ``encoded'' but hard to ``recall'': it is still stored, but out of reach of a question alone. We therefore also evaluate every checkpoint on \emph{contextual QA}. The question is preceded by a passage of about 400 tokens from one of the training documents that state the fact. The passage is cut just before the answer appears, or has every mention of the answer masked, so that it recalls the story without giving the answer. Each fact has up to three such passages. We drop passages that still reveal the answer, and passages the base model already answers correctly, since these test reading rather than memory. A fact is \emph{learned in context} when at least half of its passages lead to the correct answer at its $w_L$, and retention is defined as in closed-book QA.

\begin{figure}[!ht]
    \centering
    \includegraphics[width=0.6\textwidth]{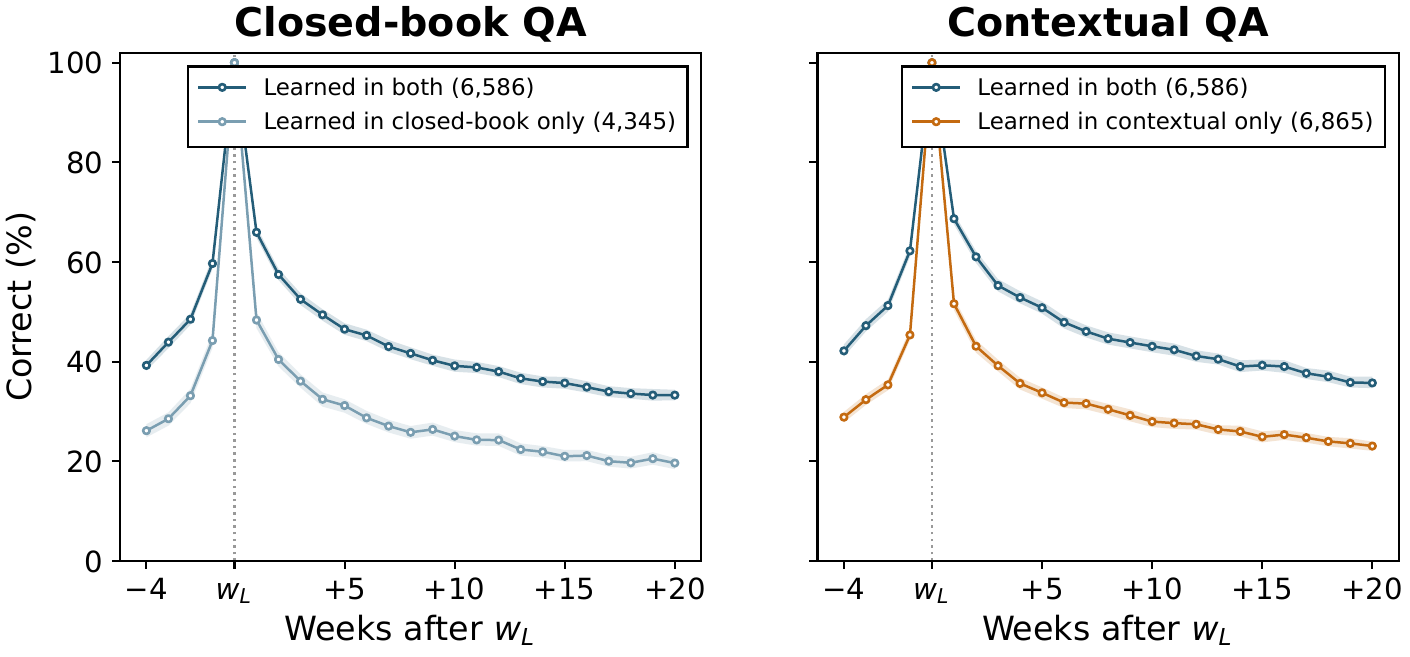}
    \caption{Share of facts still correct around the $w_L$, for facts learned in both tasks (6,586), in closed-book QA only
    (4,345, left) or in contextual QA only (6,865, right). Facts learned in both tasks are the most durable in each task.}
    \label{fig:ctx_overlap}
\end{figure}

The two tasks capture largely different facts: of the facts learned in either task, only 37\% are learned in both
(\figref{fig:ctx_overlap}). These shared facts are the most robust: about a third of them are still answered 20 weeks after $w_L$, in either task, against a fifth to a quarter for facts learned in one task only. Context does not bring
forgotten facts back: of the facts learned closed-book and forgotten 20 weeks later, only one in eight is still answered
when the passage is given. Contextual QA rarely recovers forgotten facts, suggesting that the information may no longer be encoded in an accessible form in the sense of \citet{calderon2026shelveslostkeysrecall}.

\end{document}